\documentclass{article}

\usepackage{microtype}
\usepackage{graphicx}
\usepackage{subcaption}
\usepackage{booktabs}
\usepackage{multirow}

\usepackage{hyperref}

\usepackage[preprint]{icml2027}

\usepackage{amsmath}
\usepackage{amssymb}
\usepackage{mathtools}
\usepackage{amsthm}
\usepackage{tikz}
\usetikzlibrary{arrows.meta,positioning,shapes.geometric,calc}

\definecolor{vgreen}{HTML}{059669}
\definecolor{vblue}{HTML}{0284C7}
\definecolor{vamber}{HTML}{D97706}
\definecolor{vred}{HTML}{DC2626}
\definecolor{vindigo}{HTML}{4F46E5}
\definecolor{vslate}{HTML}{0F172A}

\icmltitlerunning{Vernier3D: Beyond 3D Segmentation Toward Agent-Centric 3D Metrology}

\begin{document}

\twocolumn[
  \icmltitle{Vernier3D: Beyond Human-Centric 3D Segmentation \texorpdfstring{\\}{ }
    Toward Agent-Centric 3D Metrology}

  % Author information is automatically anonymized by icml2027.sty unless
  % the [accepted] or [preprint] option is passed.
  \begin{icmlauthorlist}
    \icmlauthor{Wentao Sun}{uwaterloo}
    \icmlauthor{Yiping Chen}{sysu}
    \icmlauthor{Zhengsen Xu}{ucalgary}
    \icmlauthor{John S. Zelek}{uwaterloo}
    \icmlauthor{Jonathan Li}{uwaterloo}
  \end{icmlauthorlist}

  \icmlaffiliation{uwaterloo}{Department of Systems Design Engineering, University of Waterloo, Waterloo, Ontario, Canada}
  \icmlaffiliation{sysu}{School of Geospatial Engineering and Science, Sun Yat-sen University, Zhuhai, Guangdong, China}
  \icmlaffiliation{ucalgary}{Department of Geomatics Engineering, University of Calgary, Calgary, Alberta, Canada}

  \icmlcorrespondingauthor{Wentao Sun}{wentao.sun@uwaterloo.ca}

  \icmlkeywords{3D Metrology, Vision-Language Models, 3D Gaussian Splatting, Embodied AI, Spatial Reasoning, ICML}

  \vskip 0.3in
]

% Prints affiliations (when accepted/preprint) and review/appearing notice.
\printAffiliationsAndNotice{}

\begin{abstract}
Vision-language models (VLMs) excel at reasoning yet struggle with centimeter-accurate 3D measurement from 2D views. Investigating this gap, we uncover an overlooked root cause: classical 3D segmentation tools optimize human-facing overlap (mIoU) rather than agent consumption, inducing three systematic failures---the \emph{Box-and-Blob Tax}, the \emph{1\%-Outlier Crash} (with real-world \emph{mIoU--metrology decoupling}), and \emph{Blind-Trust Execution}. Inspired by how humans achieve metric precision using verifiable \emph{instruments}, we propose an agent-centric 3D metrology paradigm and realize it in Vernier3D, a training-free layer combining floater-trimmed surface datums with calibrated intervals (ASDD), five analytical instruments (PVMI), and Parallax-Optimal Visual-Witness Verification for frozen 2D VLMs. Across RGB-D, SplatSeg-360 3DGS/2DGS, and LiDAR, this paradigm mitigates all three failures: lifting 5/5 real 3DGS segmentors by +12.0\,pp over \texttt{SOR+Q-OBB} ($15.9\times$ faster), cutting ScanNet chair-seat MAE to 1.52\,cm (91.7\% all-5-PVMI VLM), raising frozen VLMs on VSI-Bench to 90.1\% (+12.5--56.1\,pp over prior 3D agents), and lifting real-photo audit BalAcc to 85.0\%--86.7\%. Despite remaining limits in scale, recall, and compact-VLM auditing, this work motivates metrology-first 3D agent interfaces.
\end{abstract}

\vspace{-14pt}
\begin{center}
\small\textbf{Project Page:} {\scriptsize\url{https://w27sun.github.io/Vernier3D/}}
\end{center}
\vspace{-6pt}

\section{Introduction}
\label{sec:intro}

Modern vision-language models (VLMs) excel at reasoning and planning, yet fail at quantitative 3D measurement~\cite{openeqa,spatialvlm,vsibench}. Measuring under-desk clearance, testing whether a 52\,cm suitcase fits a furniture corridor, or estimating surface gaps from 2D views breaks down because 2D-pretrained VLMs learn qualitative relations, not metric geometry.

The standard remedy scales 3D/4D instruction tuning to bake metric geometry into VLM weights~\cite{spatialvlm,zhu2025llava3d,fan2025vlm3r,gaussianvlm}. Yet end-to-end 3D training is costly, transfers poorly across sensors, and overlooks how humans achieve centimeter accuracy. Humans also observe only 2D projections; instead of eyeballing millimeters, we use \emph{instruments}---vernier calipers, rangefinders, and floor plans---turning hard metric estimation (where 2D vision is weak) into simple visual alignment checking (seeing whether caliper jaws touch the right surfaces, where 2D vision is strong).

\begin{figure*}[t]
\centering
\includegraphics[width=\textwidth]{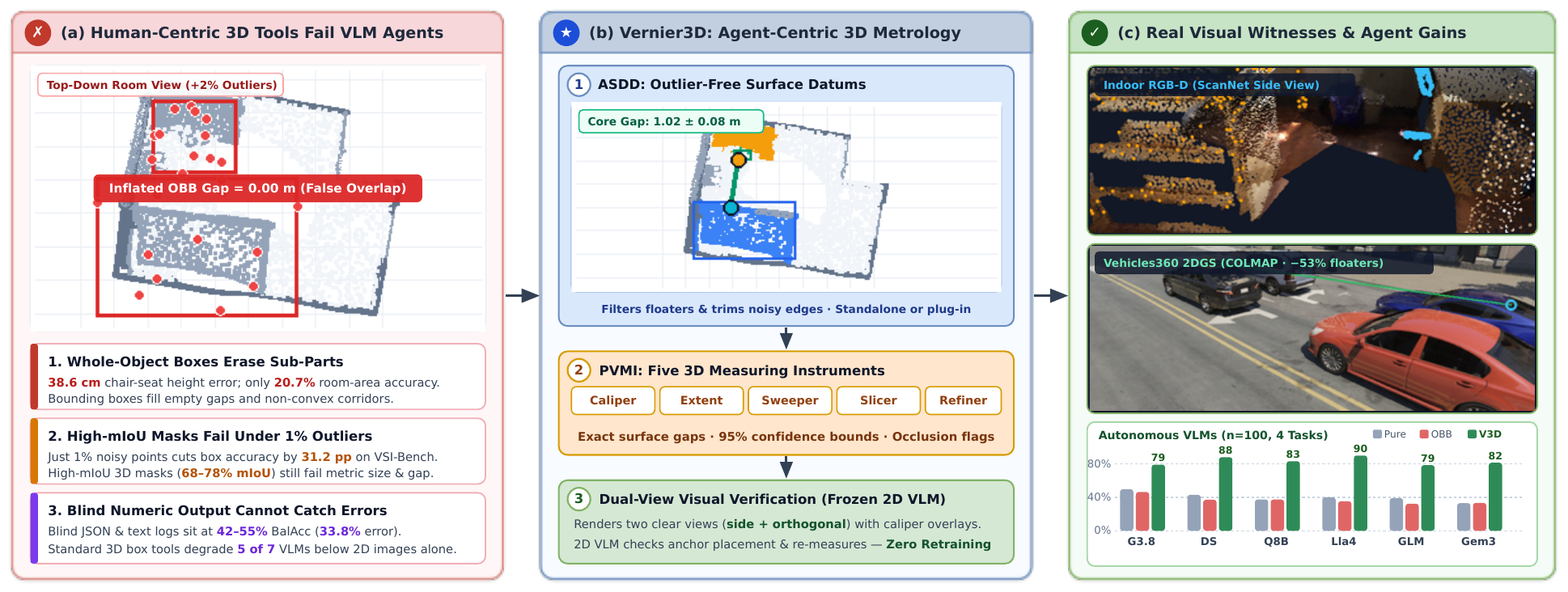}
\caption{Vernier3D: Sight to Verify, Geometry to Measure. (a)~Human-centric 3D boxes and raw masks cause three agent failures: the \emph{Box-and-Blob Tax}, the \emph{1\%-Outlier Crash} ($-31.2$\,pp on VSI-Bench), and \emph{Blind-Trust Execution} (42\%--55\% BalAcc). (b)~Vernier3D builds floater-resistant trimmed datums (ASDD) queried by five uncertainty-aware instruments (PVMI). (c)~Calipers project onto side-on calibrated views across ScanNet and SplatSeg-360 Vehicles360 2DGS~\cite{irshad2023neo360,sun2025pointgauss} for visual verification (6/7 VLMs shown; all 7 in Table~\ref{tab:vlm_live}).}
\label{fig:teaser}
\end{figure*}

However, giving VLM agents off-the-shelf 3D perception tools exposes an overlooked structural problem: classical 3D segmentation~\cite{qi2017pointnetpp,schult2023mask3d,ptv3,kolodiazhnyi2024oneformer3d,ye2024gaussiangrouping,choi2024clickgaussian,cen2025saga} optimizes human-facing overlap (mIoU/mAP), assuming humans mentally ignore floating splats, infer sub-part gaps, and spot inflated boxes. When tool-augmented 3D agents~\cite{vlmgrounder,vadar,spacetools,spacemcp} wrap these outputs in JSON APIs, our experiments (Section~\ref{sec:experiments}) uncover three systematic failures (Figure~\ref{fig:teaser}a):
\begin{enumerate}
  \item \textbf{Box-and-Blob Abstraction Tax:} Whole-object bounding boxes (AABBs/OBBs) fuse empty clearance space with solid surfaces and erase sub-parts. In our evaluations (Sections~\ref{sec:exp_vsi} and~\ref{sec:exp_ablations}), they overestimate ScanNet chair seat height by 37.8--60.9\,cm (even after \texttt{SOR+Q-OBB}), misclassify 36.7\% of corridors, and drop non-convex room-area MRA to 20.68\% (vs.\ 78.86\% with our 2D footprint).
  \item \textbf{1\%-Outlier Crash and mIoU--Metrology Decoupling:} In our benchmarks (Sections~\ref{sec:exp_vsi}--\ref{sec:exp_3dgs_seg}), 1\% floaters drops VSI-Bench OBB tools by 31.16\,pp ($73.58\% \to 42.42\%$) and raw masks by 21.13\,pp ($74.66\% \to 53.53\%$). Even with zero noise, real segmentors decouple mIoU from metrology: 77.5\%-mIoU Utonia trails 76.6\%-mIoU PTv3 on OBBs, and 68.4\%-mIoU Click-Gaussian hits 9.3\% OBB.
  \item \textbf{Blind-Trust Tool Execution:} Returning raw JSON numbers (\texttt{d=0.47\,m}) or text-only box reports without intervals, occlusion flags, or visual proof leaves agents blind to grounding slips. In our experiments (Sections~\ref{sec:exp_vlm} and~\ref{sec:exp_ablations}), 60 DesktopObjects360 real-photo audits stall at 41.7\%--55.0\% BalAcc (33.8\% error), and text box lists degrade every VLM below pure RGB.
\end{enumerate}

To address this gap, we explore a metrology-first paradigm---\emph{``Sight to Verify, Geometry to Measure''}---and present Vernier3D (Figure~\ref{fig:teaser}b--c) as a concrete, training-free realization. Rather than replacing segmentation, Vernier3D converts raw oriented 3D scenes (RGB-D~\cite{dai2017scannet}, LiDAR~\cite{liao2022kitti360}, or 2DGS~\cite{gs2d}) or upstream masks into outlier-trimmed surface supports via three modules: ASDD extracts datums with calibrated intervals, occlusion flags, and a Datum Topology Graph for local splitting (Modes~1--2); PVMI exposes five analytical tools with uncertainty propagation; and Parallax-Optimal Visual-Witness Verification projects calipers onto side-on and orthogonal views so frozen VLMs audit alignment (Mode~3).

Our contributions center on formulating this problem and demonstrating a concrete instantiation alongside its boundaries: (1)~we identify the mismatch between human-centric 3D segmentation and agent-centric 3D metrology, empirically characterizing three failure modes including real-world mIoU--metrology decoupling; (2)~we propose an initial training-free design combining vectorized ASDD datums and five uncertainty-aware PVMI instruments (Section~\ref{sec:asdd}); (3)~we introduce a parallax-optimal dual-view visual witness protocol that lets frozen VLMs audit and repair silent grounding slips; and (4)~we evaluate this approach across RGB-D, SplatSeg-360 3DGS/2DGS, KITTI-360 LiDAR, and eight frozen VLMs, mapping both where it resolves the diagnosed failures and where open limitations remain.

\section{Related Work}
\label{sec:related}

\paragraph{3D Representations and Human-Centric Perception.}
Explicit 3D reconstructions span RGB-D point clouds~\cite{dai2017scannet}, outdoor LiDAR~\cite{liao2022kitti360}, and 3D/2D Gaussian Splatting~\cite{kerbl20233dgs,gs2d}. Classical semantic and instance segmentation~\cite{qi2017pointnetpp,schult2023mask3d,ptv3,kolodiazhnyi2024oneformer3d}, open-vocabulary lifting~\cite{peng2023openscene,takmaz2023openmask3d,qin2024langsplat}, and Gaussian segmentation~\cite{ye2024gaussiangrouping,choi2024clickgaussian,cen2025saga} (including the SplatSeg-360 benchmark~\cite{lin2022urbanscene3d,irshad2023neo360,sun2025pointgauss} and 3DGS segmentors~\cite{shen2024flashsplat,jain2024gaussiancut,zhao2025isegman,marrie2025ludvig} evaluated in Section~\ref{sec:exp_3dgs_seg}) optimize human-facing mIoU/mAP. Open-vocabulary 3D scene graphs~\cite{gu2024conceptgraphs} organize object relations for navigation yet rely on whole-object boxes rather than sub-part, outlier-trimmed metric surfaces. Vernier3D instead supplies a metrology-first datum layer for VLM agents (Table~\ref{tab:paradigm}).

\begin{table}[t]
\caption{Paradigm comparison across monolithic 3D VLMs~\cite{spatialvlm,zhu2025llava3d,gaussianvlm}, OBB/MCP tools~\cite{vlmgrounder,spacetools,spacemcp}, code/mask agents~\cite{gupta2023visprog,vadar}, and active-view agents~\cite{agent3dzero,nasiriany2024pivot}.}
\label{tab:paradigm}
\begin{center}
\scriptsize
\setlength{\tabcolsep}{3.0pt}
\resizebox{\columnwidth}{!}{%
\begin{tabular}{@{}lccccc@{}}
\toprule
Paradigm & Zero VLM & Sub-Part & Floater & Calib.\ CI / & Visual \\
& Retrain & Surfaces & Resist. & Truncation & Witness \\
\midrule
Monolithic 3D VLMs & $\times$ & $\times$ & $\times$ & $\times$ & $\times$ \\
OBB / MCP Tools & $\checkmark$/RL & $\times$ & $\times$ & $\times$ & $\times$ \\
Code / Mask Agents & $\checkmark$ & Partial & $\times$ & $\times$ & $\times$ \\
Active View Agents & $\checkmark$ & $\times$ & $\times$ & $\times$ & Partial \\
\textbf{Vernier3D (Ours)} & \textbf{$\checkmark$} & \textbf{$\checkmark$} & \textbf{$\checkmark$} & \textbf{$\checkmark$} & \textbf{$\checkmark$} \\
\bottomrule
\end{tabular}%
}
\end{center}
\end{table}

\paragraph{3D Benchmarks and Monolithic 3D VLMs.}
OpenEQA~\cite{openeqa} and VSI-Bench~\cite{vsibench} revealed severe metric errors in 2D VLMs (GPT-4o reaches 34.0\% overall on VSI-Bench). Monolithic 3D VLMs fine-tune models on 3D tokens or posed video geometry---including 3D-LLM~\cite{hong20233dllm}, SpatialVLM~\cite{spatialvlm}, SpatialRGPT~\cite{spatialrgpt}, LLaVA-3D~\cite{zhu2025llava3d}, GaussianVLM~\cite{gaussianvlm}, Spatial-MLLM~\cite{wu2025spatialmllm}, VG-LLM~\cite{zheng2025vgllm}, and VLM-3R~\cite{fan2025vlm3r}. However, end-to-end 3D fine-tuning scales expensively, struggles across sensors, and provides neither calibrated clearance intervals nor visual proof. Vernier3D keeps all VLMs completely frozen.

\paragraph{Tool-Augmented 3D Agents and View Selection.}
Visual programming and prompting~\cite{gupta2023visprog,nasiriany2024pivot} showed frozen VLMs can orchestrate external tools. In 3D, Agent3D-Zero~\cite{agent3dzero} and VLM-Grounder~\cite{vlmgrounder} select views or ground boxes zero-shot, while VADAR~\cite{vadar}, SpaceTools~\cite{spacetools}, and SpaceMCP~\cite{spacemcp} synthesize Python APIs, learn RL tool policies, or expose MCP spatial tools. Concurrent work passes structured 3D lists~\cite{kocour2026structured} or offloads distance math to solvers~\cite{glantz2026seeing}. Unlike methods querying whole-object boxes or untrimmed masks without visual checks, Vernier3D provides floater-trimmed sub-part supports, calibrated error bounds, and dual-view visual auditing, complementing RL tool policies~\cite{spacetools} and structured scene inventories~\cite{kocour2026structured}.

\section{Method: Vernier3D}
\label{sec:method}

\begin{figure*}[t]
\centering
\includegraphics[width=\textwidth]{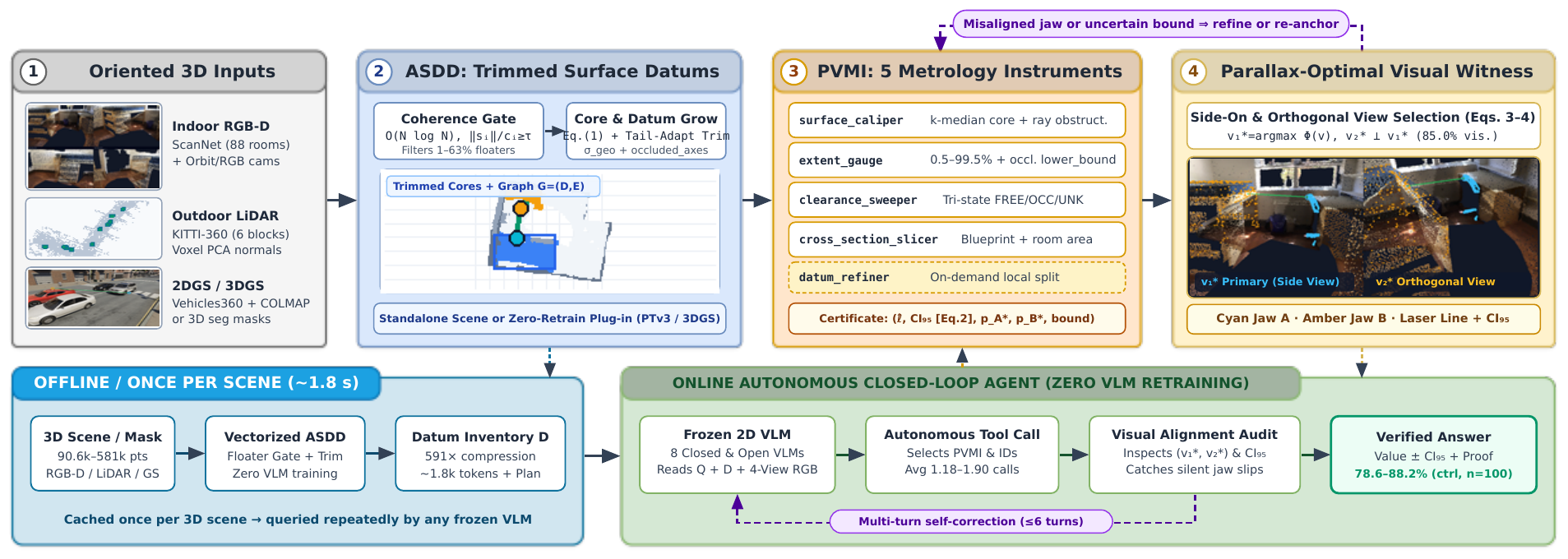}
\caption{Vernier3D system architecture. Top: Four stages transform oriented 3D inputs (ScanNet RGB-D, KITTI-360 LiDAR, or 2DGS/3DGS) into trimmed surface datums (ASDD), five uncertainty-aware tools (PVMI), and dual visual witnesses $(v_1^*, v_2^*)$. Bottom: Lightweight offline scene indexing ($\sim$1.8\,s, $591\times$ compression) feeds an online multi-turn loop where any frozen 2D VLM invokes tools, audits anchor alignment, and triggers local splitting or re-anchoring.}
\label{fig:arch}
\end{figure*}

\subsection{Unified Representation-Agnostic 3D Input}
Vernier3D ingests any oriented 3D surfel scene $\mathcal{S}=\{(\mathbf{x}_i,\mathbf{n}_i,\mathbf{f}_i,s_i,\alpha_i)\}_{i=1}^N$ with calibrated cameras $\mathcal{V}=\{(I_v,K_v,T_v)\}_{v=1}^M$, where $\mathbf{x}_i\in\mathbb{R}^3$ are metric positions, $\mathbf{n}_i\in\mathbb{S}^2$ are unit normals (mesh normals, voxel PCA on LiDAR, or 2DGS shortest axes), $\mathbf{f}_i\in\mathbb{R}^d$ are appearance/semantic features, $s_i$ are local scales, and $\alpha_i\in(0,1]$ are opacity/confidence weights (Figure~\ref{fig:arch}).

\subsection{Agent-Centric Surfel-Datum Decomposition (ASDD)}
\label{sec:asdd}
ASDD converts either a raw 3D scene (standalone mode) or an upstream segmentor's predicted masks (plug-in mode) into a compact \emph{Trimmed Datum Field} $\mathcal{D}=\{d_k\}_{k=1}^K$ and \emph{Datum Topology Graph} $\mathcal{G}=(\mathcal{D},\mathcal{E})$ in four stages:

\paragraph{Stage 1: Vectorized Hysteresis Coherence Gate.}
To reject floaters and semi-transparent Gaussian mist in $O(N\log N)$ time without eroding sharp corners or sparse LiDAR bumpers, we hash valid surfels ($\alpha_i\ge\alpha_{\min}$) onto a sparse 3D voxel grid and compute 26-connected counts $c_i$ and normal sums $\mathbf{s}_i=\sum_{j\in\mathcal{N}_{26}(i)}\mathbf{n}_j$ via sorted-key binary search. Seed voxels satisfy $c_i\ge c_{\min}$ and $\|\mathbf{s}_i\|_2/c_i \ge \tau_{\text{coh}}$; hysteresis boundary recovery retains edge voxels ($c_i\ge 2$) adjacent to seeds, pruning floaters while keeping $90^\circ$ edges.

\paragraph{Stage 2: Appearance--Normal--Planarity Region Growing.}
In standalone mode, surviving surfels form super-surfels merged into piecewise-smooth datums guided by
\begin{equation}
\begin{aligned}
E(\{d_k\}) &= \sum_{k=1}^K \sum_{i\in d_k}\Bigl(\lambda_p |\mathbf{n}_k^\top(\mathbf{x}_i-\boldsymbol{\mu}_k)|^2 \\
&\quad + \lambda_n (1 - \mathbf{n}_k^\top\mathbf{n}_i) + \lambda_f \|\mathbf{f}_i-\bar{\mathbf{f}}_k\|_2^2\Bigr) + \lambda_c K,
\end{aligned}
\label{eq:asdd_energy}
\end{equation}
via greedy curvature-seeded growing with periodic plane refitting (Appendix~\ref{app:notes}). Signed normal compatibility ($\mathbf{n}_k^\top\mathbf{n}_i\ge\cos\theta_{\text{grow}}$) separates opposing and orthogonal faces---splitting a desk into tabletop, underside clearance plane, and legs, or a chair into seat and backrest.

\paragraph{Stage 3: Connected-Component Guard and Tail-Adaptive Trimming.}
Each datum or upstream mask $\mathcal{S}_k$ undergoes: (a)~a 26-connected guard retaining the dominant component plus parts with $\ge 18\%$ mass, removing disconnected clumps; and (b)~tail-adaptive trimming fitting an SVD frame on the inner 85\% core and measuring per-axis tail heaviness $\rho_a=(Q_{0.99}-Q_{0.01})/\text{IQR}_a$ ($\rho_a=1.96$ for a uniform solid). Clean axes ($\rho_a\le\rho_{\text{clean}}$) keep a Tukey envelope $[Q_{0.25}-\eta\text{IQR}_a,\,Q_{0.75}+\eta\text{IQR}_a]$ (preserving corners and sparse bumpers), whereas heavy-tailed bleed axes ($\rho_a>\rho_{\text{clean}}$) tighten toward anisotropic MAD bounds $|z_{i,a}-\tilde{z}_a|\le\kappa\max(1.4826\,\text{MAD}(z_{i,a}),\epsilon_0)$. From $\mathcal{S}_k^{\text{core}}$, we estimate surface uncertainty $\sigma_k^{\text{geo}}=\sqrt{\hat{\sigma}_{\perp,k}^2 + (0.5\bar{s}_k)^2}$, boundary spacing $\sigma_{e,k}$, and \texttt{occluded\_axes}.

\paragraph{Stage 4: Datum Topology Graph and Local Splitting.}
Typed edges $\mathcal{E}$ store \texttt{SUPPORTS}, \texttt{ADJACENT}, and \texttt{OPPOSING\_CLEARANCE} ($\mathbf{n}_a^\top\mathbf{n}_b\le -0.75$) relations. Whenever verification flags merged sub-parts, \texttt{datum\_refiner} re-runs Stage~2 locally inside $d_k$ with tightened thresholds. In plug-in mode over an existing 3D segmentor, ASDD runs Stages~1 and~3 directly on each predicted mask with zero retraining.

\subsection{Probabilistic Virtual Metrology Instruments (PVMI)}
\label{sec:pvmi}
Rather than querying raw points or boxes, the VLM invokes five analytical 3D instruments strictly on core supports $\mathcal{S}^{\text{core}}$, each returning an estimate $\hat{\ell}$, calibrated 95\% CI, and 3D anchors $(\mathbf{p}_A^*,\mathbf{p}_B^*)$ (schemas in Appendix~\ref{app:tools}):
\begin{enumerate}
  \item \textbf{\texttt{surface\_caliper}:} Computes surface gaps between targets $A$ and $B$ (3D shortest, vertical, horizontal, normal-projected, or center-to-surface) as the median across the $k{=}3$ point-disjoint closest core pairs---preventing single-outlier shortcuts without biasing sparse scans---returning the median pair as $(\mathbf{p}_A^*,\mathbf{p}_B^*)$ with ray-obstruction checks.
  \item \textbf{\texttt{extent\_gauge}:} Measures tail-adaptive quantile extents ($0.5\%$--$99.5\%$ clean; $1\%$--$99\%$ heavy-tailed) along gravity or horizontal axes, plus floor elevation and \texttt{lower\_bound} occlusion flags.
  \item \textbf{\texttt{clearance\_sweeper}:} Sweeps a rigid box $(L,W,H)$ on a $3$\,cm voxel grid separating observed \texttt{FREE}/\texttt{OCCUPIED} from unobserved \texttt{UNKNOWN} space, returning \texttt{PASS}, \texttt{COLLISION}, or an uncertainty flag and bottleneck anchors.
  \item \textbf{\texttt{cross\_section\_slicer}:} Projects a slab of core datums into a 2D orthographic blueprint and computes non-convex room area via hole-filled occupancy.
  \item \textbf{\texttt{datum\_refiner}:} Locally splits a coarse datum on demand when sub-part precision is needed.
\end{enumerate}

\paragraph{Uncertainty Propagation and Calibration.}
We combine thickness, edge spacing, and scale in quadrature:
\begin{equation}
\delta_\ell = \sqrt{(\sigma_A^{\text{geo}})^2 + (\sigma_B^{\text{geo}})^2 + \sigma_{e,A}^2 + \sigma_{e,B}^2 + (\sigma_{\text{scale}}\hat{\ell})^2},
\label{eq:uncertainty}
\end{equation}
scaling $\delta_\ell$ into calibrated intervals $\hat{\ell}\pm q_{95}\delta_\ell$ via scene-split conformal calibration~\cite{angelopoulos2023conformal} (Section~\ref{sec:exp_ablations}, Appendix~\ref{app:notes}).

% Placed here (on Page 4) so Table 2 lands at the top of Page 5 alongside Section 4.1.
\begin{table*}[t]
\caption{Core geometric comparison on official VSI-Bench metric tasks (88/88 ScanNet rooms, 1,047/1,051 Qs). \emph{Real Neural PC} runs unmodified checkpoints on RTX~4090 (zero GT masks, zero synth noise); \emph{Equal-RoomFP} shares the identical 2D floor footprint (64.89\% \texttt{RoomSz}) to isolate object geometry (Obj3), while Vernier3D's full-room occupancy reaches 78.86\% (Figure~\ref{fig:quant_panels}a). Full 23-row table (all 4 RGB-video VLMs, clustered clumps, and 0\%--5\% classical sweeps) in Appendix~\ref{app:extended_tables} (Table~\ref{tab:app_vsi_full}).}
\label{tab:vsi_scannet}
\centering
{\scriptsize
\setlength{\tabcolsep}{3.5pt}
\resizebox{\textwidth}{!}{%
\begin{tabular}{@{}llccccccccc@{}}
\toprule
Regime & Method & Mask / mIoU & \textbf{Obj3 (\%)} & \textbf{Avg4 (\%)} & ObjSize & AbsDist & RelDist & RoomSz & AbsMAE (cm) & SzMAE (cm) \\
\midrule
\multirow{2}{*}{\emph{Ref.\ RGB-Video}}
 & GPT-4o~\cite{vsibench} & RGB Video & -- & 34.00$^*$ & 43.80 & 5.30 & -- & 38.20 & -- & -- \\
 & VLM-3R-7B~\cite{fan2025vlm3r} & RGB Video & 61.33 & 62.78 & 69.20 & 49.40 & 65.40 & 67.10 & -- & -- \\
\midrule
\multirow{3}{*}{\emph{Real Neural PC}}
 & Point Transformer V3~\cite{ptv3} {\tiny(OBB$\to$\textbf{+V3D})} & 76.6\% & 38.0$\to$\textbf{39.3} & 41.69$\to$\textbf{46.97} & 55.9$\to$55.7 & 21.5$\to$\textbf{26.9} & 36.7$\to$35.3 & 52.6$\to$\textbf{70.0} & 150.1$\to$140.4 & 39.2$\to$39.7 \\
 & Sonata~\cite{wu2025sonata} {\tiny(OBB$\to$\textbf{+V3D})} & 72.3\% & 33.1$\to$\textbf{36.0} & 37.76$\to$\textbf{44.08} & 51.5$\to$\textbf{51.7} & 14.1$\to$\textbf{21.2} & 33.8$\to$\textbf{35.0} & 51.7$\to$\textbf{68.4} & 169.3$\to$159.3 & 38.7$\to$39.4 \\
 & Utonia~\cite{zhang2026utonia} {\tiny(OBB$\to$\textbf{+V3D})} & \textbf{77.5\%} & 34.3$\to$\textbf{35.5} & 38.85$\to$\textbf{43.87} & 50.3$\to$50.3 & 17.7$\to$\textbf{24.0} & 35.1$\to$32.2 & 52.4$\to$\textbf{69.0} & 164.5$\to$153.7 & 40.4$\to$40.4 \\
\midrule
\multirow{5}{*}{\shortstack[l]{\emph{Boundary Bleed}\\{\tiny(80.5\% mIoU,}\\{\tiny Equal RoomFP)}}}
 & OBB-Box (+Same RoomFP) & 80.5\% & 43.19 & 48.61 & 23.37 & 24.41 & 81.78 & 64.89 & 82.4 & 61.8 \\
 & Raw-Mask~\cite{vadar} (+Same RoomFP) & 80.5\% & 49.84 & 53.60 & 23.37 & 35.07 & 91.09 & 64.89 & 66.8 & 61.8 \\
 & ROR+LCC~\cite{rusu2011pcl} (11.1\,ms) & 80.5\% & 70.69 & 69.24 & 62.75 & 62.12 & 87.21 & 64.89 & 34.9 & 21.8 \\
 & SOR+Q-OBB~\cite{rusu2011pcl} (49.2\,ms) & 80.5\% & 77.35 & 74.23 & \textbf{68.62} & 69.62 & \textbf{93.80} & 64.89 & 27.6 & \textbf{14.9} \\
 & \textbf{Vernier3D (Ours, 9.6\,ms, 5.1$\times$ faster)} & 80.5\% & \textbf{78.01} & \textbf{74.73} & 66.49 & \textbf{75.68} & 91.86 & 64.89 & \textbf{21.6} & 19.7 \\
\midrule
\multirow{2}{*}{\shortstack[l]{\emph{5\% Floaters}\\{\tiny(Equal RoomFP)}}}
 & OBB-Box / Raw-Mask & -- & 41.07 / 56.00 & 47.02 / 58.22 & 21.54 & 22.20 / 57.30 & 79.46 / 89.15 & 64.89 & 89.5 / 41.3 & 60.3 \\
 & \textbf{Vernier3D (Ours; 0\%$\to$5\%)} & -- & \textbf{91.32} / \textbf{91.59} & \textbf{84.71} / \textbf{84.91} & 92.08 / 92.25 & 86.52 / 87.16 & \textbf{95.35} / \textbf{95.35} & 64.89 & 14.1 / \textbf{13.4} & \textbf{6.9} / \textbf{6.9} \\
\bottomrule
\end{tabular}%
}}
\par\smallskip{\scriptsize\raggedright $^*$Full 8-task VSI-Bench average~\cite{vsibench}. On clean 0\% meshes Vernier3D leads \texttt{SOR+Q-OBB} (91.32\% vs.\ 91.22\%); full 0\%--5\% and clump sweeps in Table~\ref{tab:app_vsi_full}.\par}
\end{table*}

\subsection{Parallax-Optimal Visual-Witness Verification}
\label{sec:witness}
Numbers alone cannot tell a VLM when a tool silently grounded the wrong instance. Vernier3D projects 3D anchors $(\mathbf{p}_A^*,\mathbf{p}_B^*)$ onto calibrated views selected by three criteria: both anchors visible in frame, side-on viewing of axis $\mathbf{u}=(\mathbf{p}_B^*-\mathbf{p}_A^*)/\|\mathbf{p}_B^*-\mathbf{p}_A^*\|$ to minimize foreshortening, and readable projected span $s_v$ near $s^*=0.35$. With unit viewing ray $\hat{\mathbf{r}}_v$ from camera $v$ to midpoint $\mathbf{m}=\frac{1}{2}(\mathbf{p}_A^*+\mathbf{p}_B^*)$, we score cameras by
\begin{equation}
\begin{aligned}
\Phi(v) &= \text{Vis}_v(\mathbf{p}_A^*)\,\text{Vis}_v(\mathbf{p}_B^*)\,\max\!\bigl(0.05,\,(1-\gamma|\hat{\mathbf{r}}_v^\top\mathbf{u}|)^{1.5}\bigr) \\
&\quad \cdot\exp\!\left(-\frac{(\log s_v - \log s^*)^2}{2\sigma_s^2}\right).
\end{aligned}
\label{eq:witness_score}
\end{equation}
Maximizing Equation~\eqref{eq:witness_score} selects the side-on primary view $v_1^*$; to rule out monocular depth ambiguity, we pair it with a wide-baseline secondary view:
\begin{equation}
v_2^* = \arg\max_{v\neq v_1^*} \Phi(v)\,\max\bigl(0,\,1-|\hat{\mathbf{r}}_v^\top\hat{\mathbf{r}}_{v_1^*}|\bigr)^\beta.
\label{eq:orth_view}
\end{equation}
On spotting a misaligned jaw or ambiguous interval in $(v_1^*, v_2^*)$, the VLM invokes \texttt{datum\_refiner} or re-queries (closed-loop pseudocode in Algorithm~\ref{alg:vernier}, Appendix~\ref{app:tools}). Visual witnesses are adaptively gated onto calibrated real/dense views or explicit verification triggers so sparse splats never distract compact VLMs.

\section{Experiments}
\label{sec:experiments}

We evaluate Vernier3D across four 3D representations (ScanNet RGB-D, real 3DGS/2DGS, and KITTI-360 LiDAR), nine unmodified neural 3D architectures (four point-cloud/instance backbones and five 3DGS segmentors), strong classical filters, and eight autonomous frozen VLM agents. Sections~\ref{sec:exp_vsi}--\ref{sec:exp_3dgs_seg} evaluate geometric metrology on VSI-Bench ScanNet and real 3DGS masks; Section~\ref{sec:exp_vlm} benchmarks autonomous multi-turn VLMs and published 3D agents; Section~\ref{sec:exp_ablations} covers sub-parts, corridor passability, visual-witness self-correction, calibration, and cross-domain checks. Full tables, per-task breakdowns, KITTI-360 sweeps, and ablations are in Appendices~\ref{app:hparams}--\ref{app:extended_tables}.

\begin{figure*}[t]
\centering
\includegraphics[width=\textwidth,trim=10pt 4pt 10pt 4pt,clip]{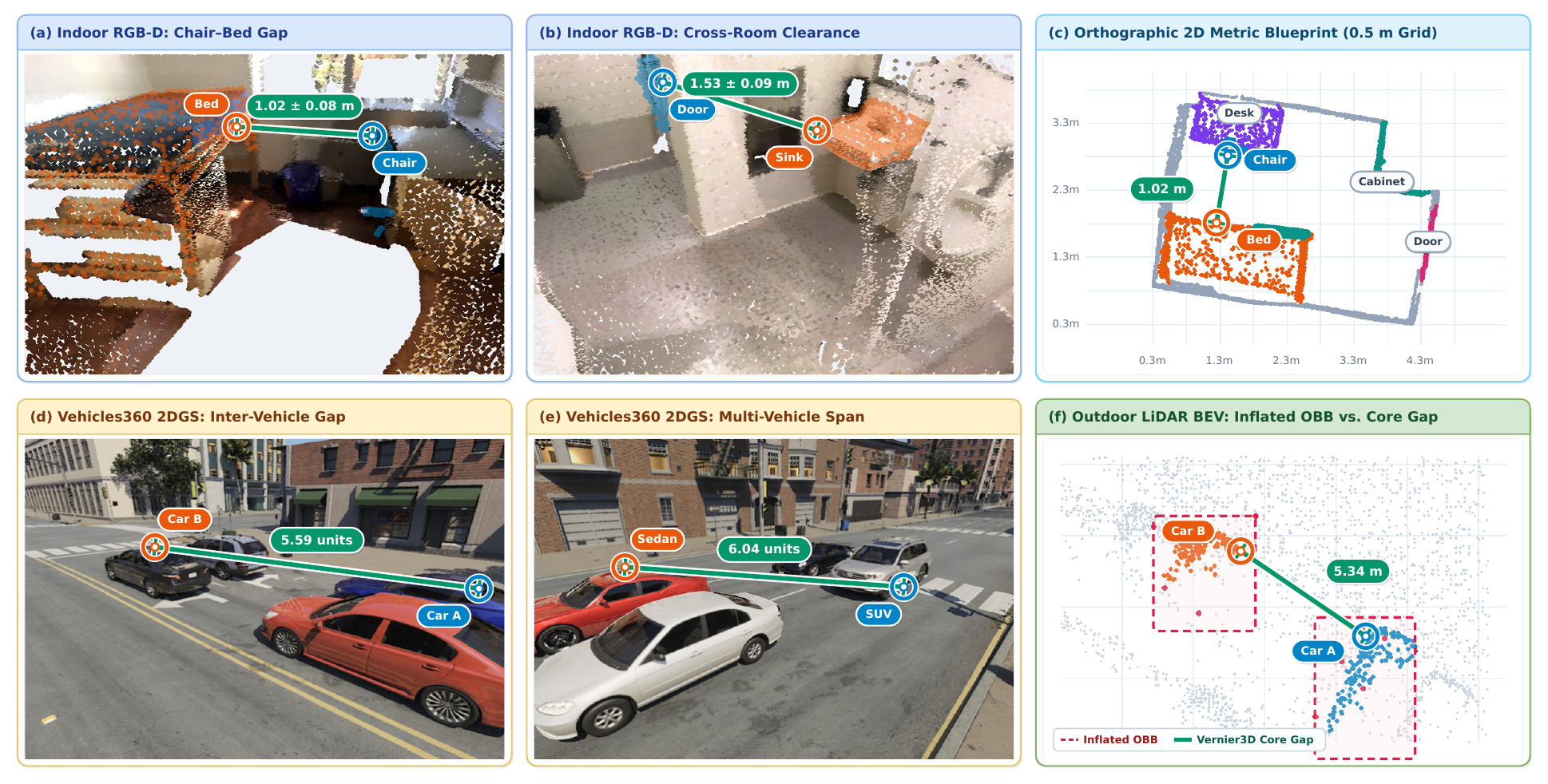}
\caption{Cross-domain qualitative gallery. Top (ScanNet RGB-D): (a--b)~side-on visual witnesses anchoring chair--bed ($1.02\pm 0.08$\,m) and door--sink ($1.53\pm 0.09$\,m) surfaces; (c)~orthographic 2D metric blueprint ($0.5$\,m grid). Bottom (2DGS \& LiDAR): (d--e)~caliper overlays on SplatSeg-360 Vehicles360 2DGS street renders~\cite{irshad2023neo360,sun2025pointgauss} after filtering 46.6\%--53.3\% floaters; (f)~KITTI-360 LiDAR BEV comparing red OBBs (2\% multipath) vs.\ green core gap ($5.34$\,m).}
\label{fig:gallery}
\end{figure*}

\subsection{VSI-Bench ScanNet Evaluation}
\label{sec:exp_vsi}
Table~\ref{tab:vsi_scannet} summarizes geometric metrology across all 88 VSI-Bench ScanNet rooms (1,047 matched metric questions; \citealp{vsibench}) scored by Mean Relative Accuracy (MRA) on \texttt{ObjSize}, \texttt{AbsDist}, \texttt{RoomSz} and 4-way MCQ on \texttt{RelDist} (full protocol and 23-row breakdown in Appendices~\ref{app:notes} and~\ref{app:extended_tables}). Equal-room-footprint rows report the 3-object-task mean (Obj3) using an identical 2D floor footprint for all baselines.

Two insights emerge: (1)~\emph{Visual mIoU decouples from metrology:} unmodified closed-set backbones (72.3\%--77.5\% mIoU) stall at 37.8\%--41.7\% OBB accuracy---with highest-mIoU Utonia trailing PTv3---while Vernier3D raises every backbone by $+5.0$--$6.3$\,pp. (2)~\emph{Bleed suppression and whole-object trade-offs:} under 80.5\%-mIoU coherent boundary bleed, Vernier3D improves over raw wrappers ($+21.1$--$26.1$\,pp Avg4) and classical filters, leading Obj3 (78.01\%) and cutting \texttt{AbsMAE} from 27.6 to 21.6\,cm by excising 67.8\% of bleed points $5.1\times$ faster than \texttt{SOR+Q-OBB} (9.6 vs.\ 49.2\,ms/inst). Across 0\%--5\% floaters, OBB/Raw-Mask collapse while Vernier3D stays at 91.3\%--91.6\%, within 0.6\,pp of \texttt{SOR+Q-OBB} (Appendices~\ref{app:diagnostics}, \ref{app:extended_tables}).

\subsection{Evaluation on Real 3DGS Segmentors}
\label{sec:exp_3dgs_seg}
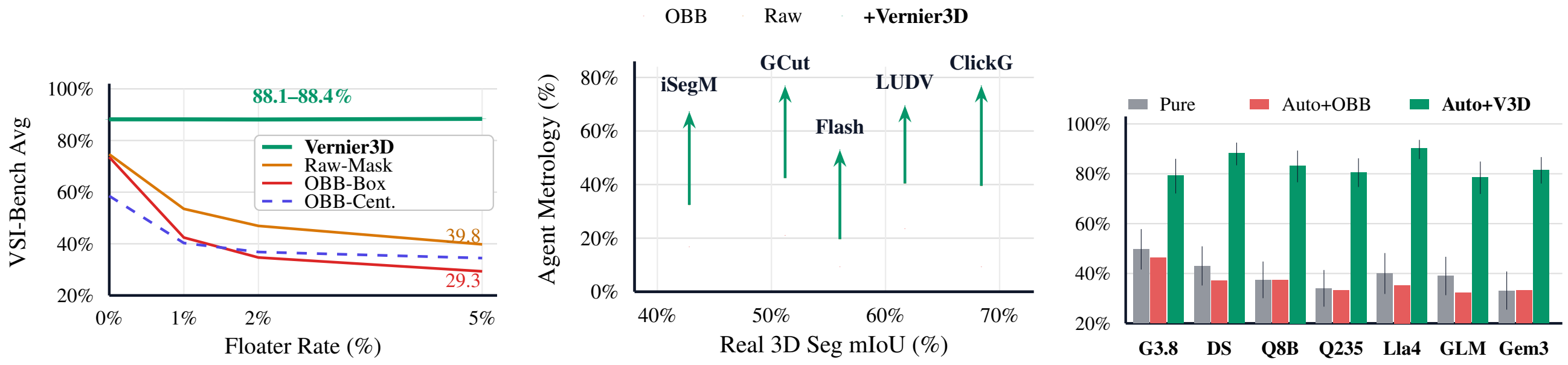
\begin{figure*}[t]
\centering
\begin{minipage}[b]{0.325\textwidth}
\centering
\resizebox{\linewidth}{!}{%
\begin{tikzpicture}[xscale=0.78, yscale=0.027]
  \foreach \y in {20,40,60,80,100} {
    \draw[gray!25, thin] (0,\y) -- (5.2,\y);
    \node[left=1pt, font=\tiny] at (0,\y) {\y\%};
  }
  \foreach \x in {0,1,2,5} {
    \draw[gray!15, thin] (\x,20) -- (\x,100);
    \node[below=1pt, font=\tiny] at (\x,20) {\x\%};
  }
  \draw[vslate, thick] (0,20) -- (5.2,20);
  \draw[vslate, thick] (0,20) -- (0,102);
  \node[below=9pt, font=\scriptsize] at (2.6,20) {Floater Rate (\%)};
  \node[rotate=90, font=\scriptsize] at (-1.20,60) {VSI-Bench Avg};
  \draw[vgreen, very thick] (0,88.20) -- (1,88.19) -- (2,88.14) -- (5,88.38);
  \foreach \x/\y in {0/88.2, 1/88.2, 2/88.1, 5/88.4} {\fill[vgreen] (\x,\y) circle (1.7pt);}
  \node[above=1pt, font=\tiny\bfseries, color=vgreen] at (2.6,88.6) {88.1--88.4\%};
  \draw[vamber, thick] (0,74.66) -- (1,53.53) -- (2,46.93) -- (5,39.78);
  \draw[vred, thick] (0,73.58) -- (1,42.42) -- (2,34.69) -- (5,29.34);
  \draw[vindigo, thick, dashed] (0,58.53) -- (1,40.30) -- (2,36.82) -- (5,34.47);
  \node[right, font=\tiny, color=vamber!90!black] at (4.35,43.2) {39.8};
  \node[right, font=\tiny, color=vred] at (4.35,25.8) {29.3};
  \draw[gray!45, fill=white, rounded corners=1.5pt] (1.95,53) rectangle (5.15,82);
  \draw[vgreen, very thick] (2.05,77.5) -- (2.45,77.5); \node[right, font=\tiny] at (2.46,77.5) {\textbf{Vernier3D}};
  \draw[vamber, thick] (2.05,70.5) -- (2.45,70.5); \node[right, font=\tiny] at (2.46,70.5) {Raw-Mask};
  \draw[vred, thick] (2.05,63.5) -- (2.45,63.5); \node[right, font=\tiny] at (2.46,63.5) {OBB-Box};
  \draw[vindigo, thick, dashed] (2.05,56.5) -- (2.45,56.5); \node[right, font=\tiny] at (2.46,56.5) {OBB-Cent.};
\end{tikzpicture}%
}

{\scriptsize (a) VSI-Bench ScanNet (88 scenes, 1,047 Qs)}
\end{minipage}
\hfill
\begin{minipage}[b]{0.325\textwidth}
\centering
\resizebox{\linewidth}{!}{%
\begin{tikzpicture}[xscale=0.115, yscale=0.027]
  \foreach \y in {0,20,40,60,80} {
    \draw[gray!25, thin] (38,\y) -- (73,\y);
    \node[left=1pt, font=\tiny] at (38,\y) {\y\%};
  }
  \foreach \x in {40,50,60,70} {
    \draw[gray!15, thin] (\x,0) -- (\x,84);
    \node[below=1pt, font=\tiny] at (\x,0) {\x\%};
  }
  \draw[vslate, thick] (38,0) -- (73,0);
  \draw[vslate, thick] (38,0) -- (38,86);
  \node[below=9pt, font=\scriptsize] at (55.5,0) {Real 3D Seg mIoU (\%)};
  \node[rotate=90, font=\scriptsize] at (30.5,42) {Agent Metrology (\%)};
  \foreach \x/\yobb/\yraw/\yver/\lbl in {
    42.8/16.7/32.4/67.3/iSegM,
    51.2/21.0/42.4/76.9/GCut,
    56.0/9.3/19.6/53.0/Flash,
    61.7/23.5/40.4/69.6/LUDV,
    68.4/9.3/39.5/77.0/ClickG
  }{
    \draw[-{Stealth[length=1.7mm]}, vgreen, thick] (\x,\yraw) -- (\x,\yver);
    \fill[vred] (\x,\yobb) circle (1.5pt);
    \fill[vamber] (\x,\yraw) circle (1.7pt);
    \fill[vgreen] (\x,\yver) circle (2.0pt);
    \node[above=1pt, font=\tiny\bfseries, color=vslate] at (\x,\yver) {\lbl};
  }
  \fill[vred] (38.8,103) circle (1.5pt); \node[right, font=\tiny] at (39.6,103) {OBB};
  \fill[vamber] (47.5,103) circle (1.7pt); \node[right, font=\tiny] at (48.3,103) {Raw};
  \fill[vgreen] (56.2,103) circle (1.9pt); \node[right, font=\tiny] at (57.0,103) {\textbf{+Vernier3D}};
\end{tikzpicture}%
}

{\scriptsize (b) 5 Real 3DGS Segmentors (SplatSeg-360, 0\% synth)}
\end{minipage}
\hfill
\begin{minipage}[b]{0.325\textwidth}
\centering
\resizebox{\linewidth}{!}{%
\begin{tikzpicture}[xscale=0.275, yscale=0.027]
  \foreach \y in {20,40,60,80,100} {
    \draw[gray!25, thin] (0,\y) -- (17.2,\y);
    \node[left=1pt, font=\tiny] at (0,\y) {\y\%};
  }
  \draw[vslate, thick] (0,20) -- (17.2,20);
  \draw[vslate, thick] (0,20) -- (0,103);
  \foreach \x/\vp/\pl/\ph/\vo/\vv/\vl/\vh/\lbl in {
    0.30/49.7/41.6/57.8/46.4/79.2/72.1/86.0/G3.8,
    2.70/43.0/35.2/50.9/37.1/88.2/83.4/92.5/DS,
    5.10/37.4/30.1/44.8/37.4/83.3/76.6/89.3/Q8B,
    7.50/33.9/26.7/41.4/33.3/80.6/74.7/86.2/Q235,
    9.90/40.0/31.8/48.2/35.3/90.1/85.9/93.6/Lla4,
    12.30/39.0/31.3/46.7/32.3/78.6/71.9/84.9/GLM,
    14.70/33.0/25.5/40.8/33.3/81.5/76.1/86.7/Gem3
  }{
    \fill[vslate!45] (\x,20) rectangle (\x+0.62,\vp);
    \draw[vslate, very thin] (\x+0.31,\pl) -- (\x+0.31,\ph);
    \fill[vred!75] (\x+0.68,20) rectangle (\x+1.30,\vo);
    \fill[vgreen] (\x+1.36,20) rectangle (\x+1.98,\vv);
    \draw[vslate, very thin] (\x+1.67,\vl) -- (\x+1.67,\vh);
    \node[below=2pt, font=\tiny\bfseries] at (\x+0.99,20) {\lbl};
  }
  \fill[vslate!45] (0.10,106) rectangle (0.85,110); \node[right, font=\tiny] at (0.90,108) {Pure};
  \fill[vred!75] (4.90,106) rectangle (5.65,110); \node[right, font=\tiny] at (5.70,108) {Auto+OBB};
  \fill[vgreen] (11.20,106) rectangle (11.95,110); \node[right, font=\tiny] at (12.00,108) {\textbf{Auto+V3D}};
\end{tikzpicture}%
}

{\scriptsize (c) 7 Autonomous VLMs ($n{=}100$, 4 Tasks, 95\% CI)}
\end{minipage}
\caption{Quantitative results across ScanNet floaters, real 3DGS segmentors, and 7 autonomous VLMs. (a)~VSI-Bench ScanNet floater curve (native room estimators). (b)~\emph{mIoU--Metrology Decoupling} across 5 real 3DGS segmentors on SplatSeg-360~\cite{lin2022urbanscene3d,sun2025pointgauss}: Vernier3D lifts all 5 by $+29.2$--$34.9$\,pp. (c)~On 100 VSI-Bench questions across 4 tasks, autonomous OBB tools degrade 5/7 VLMs below Pure RGB, while Vernier3D lifts all 7 to 78.6\%--90.1\%.}
\label{fig:quant_panels}
\end{figure*}

We evaluate five published 3DGS segmentors---FlashSplat~\cite{shen2024flashsplat}, GaussianCut~\cite{jain2024gaussiancut}, Click-Gaussian~\cite{choi2024clickgaussian}, iSegMan~\cite{zhao2025isegman}, and LUDVIG~\cite{marrie2025ludvig}---on the SplatSeg-360 benchmark~\cite{sun2025pointgauss}, which comprises four subsets: Residence360, Campus360, Vehicles360, and DesktopObjects360, where Vehicles360 source images come from the NeRDS 360 dataset~\cite{irshad2023neo360} and Residence360 and Campus360 originate from UrbanScene3D~\cite{lin2022urbanscene3d}. Using each model's saved 3D instance masks across 11 real scenes from DesktopObjects360 (6 scenes) and Residence360 (5 scenes) with zero synthetic noise (85--91 instances, 283--327 non-touching pairs/model; Appendix~\ref{app:notes}), Table~\ref{tab:real_3dgs_seg} and Figure~\ref{fig:quant_panels}b expose severe mIoU--metrology decoupling: Click-Gaussian leads 3D mIoU (68.4\%) yet drops to 9.3\% OBB accuracy (159.2\% size error) due to coherent semi-transparent Gaussian halos that $k$-NN filters only partially trim (\texttt{SOR+Q-OBB} 56.8\% at 297\,ms/inst). Combining opacity-coherence gating with tail-adaptive core trimming, Vernier3D lifts every model by $+29.2$--$34.9$\,pp over Raw-Mask, improves all 5/5 models over \texttt{SOR+Q-OBB} by $+12.0$\,pp (69.6\% disjoint; Click-Gaussian 79.2\%) at $15.9\times$ speed, and keeps $+9.4$\,pp across 5/5 models on raw GT.

\begin{table*}[t]
\caption{Five real published 3DGS segmentors on 11 SplatSeg-360 scenes~\cite{lin2022urbanscene3d,sun2025pointgauss} (DesktopObjects360 \& Residence360, zero synthetic noise). Vernier3D sweeps 5/5 models over \texttt{SOR+Q-OBB} (+12.0\,pp mean at $15.9\times$ speed: 18.6 vs.\ 297.0\,ms/inst); disjoint $k$-median reaches 69.6\% (Click-Gaussian 79.2\%), and unmodified raw GT preserves a 5/5 sweep (64.6\% vs.\ 55.2\%, +9.4\,pp).}
\label{tab:real_3dgs_seg}
\centering
{\scriptsize
\setlength{\tabcolsep}{3.0pt}
\resizebox{\textwidth}{!}{%
\begin{tabular}{@{}lcccccccccc@{}}
\toprule
Published 3DGS Segmentor & 3D mIoU & OBB & Raw & ROR+LCC & SOR+Q-OBB & \textbf{+Vernier3D} & $\Delta$ vs.\ SOR & ObjSize (Raw$\to$Ours) & AbsGap (Raw$\to$Ours) & Size Err\% (Raw$\to$Ours) \\
\midrule
FlashSplat~\cite{shen2024flashsplat} & 56.0\% & 9.3 & 19.6 & 33.7 & 47.1 & \textbf{53.0} & \textcolor{vgreen}{+5.9} & 6.2 $\to$ \textbf{75.7} & 36.3 $\to$ \textbf{63.5} & 171.0 $\to$ \textbf{33.6} \\
GaussianCut~\cite{jain2024gaussiancut} & 51.2\% & 21.0 & 42.4 & 58.6 & 60.2 & \textbf{76.9} & \textcolor{vgreen}{+16.7} & 22.0 $\to$ \textbf{76.4} & 60.0 $\to$ \textbf{77.5} & 105.9 $\to$ \textbf{17.1} \\
Click-Gaussian~\cite{choi2024clickgaussian} & \textbf{68.4\%} & 9.3 & 39.5 & 53.9 & 72.2 & \textbf{77.0} & \textcolor{vgreen}{+4.8} & 2.1 $\to$ \textbf{78.3} & 61.2 $\to$ \textbf{79.7} & 159.2 $\to$ \textbf{17.4} \\
iSegMan~\cite{zhao2025isegman} & 42.8\% & 16.7 & 32.4 & 53.4 & 51.5 & \textbf{67.3} & \textcolor{vgreen}{+15.8} & 17.0 $\to$ \textbf{66.5} & 46.1 $\to$ \textbf{70.5} & 156.8 $\to$ \textbf{35.1} \\
LUDVIG~\cite{marrie2025ludvig} & 61.7\% & 23.5 & 40.4 & 48.7 & 53.0 & \textbf{69.6} & \textcolor{vgreen}{+16.6} & 25.9 $\to$ \textbf{71.3} & 47.5 $\to$ \textbf{72.0} & 120.8 $\to$ \textbf{27.4} \\
\midrule
5-Model Macro Average & 56.0\% & 16.0 & 34.9 & 49.7 & 56.8 & \textbf{68.8} & \textcolor{vgreen}{\textbf{+12.0}} & 14.6 $\to$ \textbf{73.7} & 50.2 $\to$ \textbf{72.7} & 142.7 $\to$ \textbf{26.1} \\
\bottomrule
\end{tabular}%
}}
\end{table*}

\subsection{Autonomous Multi-Turn VLM Agent Evaluation}
\label{sec:exp_vlm}
We benchmark autonomous multi-turn reasoning on 100 uniform-strided VSI-Bench ScanNet questions across seven frozen VLMs plus offline single-GPU Qwen2.5-VL-7B~\cite{bai2025qwen25vl} (API IDs, costs, and schemas in Appendices~\ref{app:models}--\ref{app:tools}), testing 2\%-floater and zero-GT OneFormer3D~\cite{kolodiazhnyi2024oneformer3d} + PTv3-ScanNet200~\cite{rozenberszki2022scannet200,ptv3} stacks plus three published 3D agents (Table~\ref{tab:vlm_live}, Figure~\ref{fig:quant_panels}c; full controls in Appendix~\ref{app:competitors}).

\begin{table*}[t]
\caption{Autonomous multi-turn VLMs and head-to-head published 3D agents ($n=100$ VSI-Bench ScanNet Qs, 4 tasks, 59-room clustered 95\% CIs; frozen VLMs: \citealp{bai2025qwen3vl,glmv2025glm45v,gemma2025gemma3,meta2025llama4,deepseek2026flash,gemini2026flash}; local Qwen2.5-VL-7B: \citealp{bai2025qwen25vl}). Full \texttt{Text-Box}, \texttt{SOR+Q-OBB}, and PTv3-20 controls in Table~\ref{tab:app_vlm_full}.}
\label{tab:vlm_live}
\centering
{\scriptsize
\setlength{\tabcolsep}{3.4pt}
\resizebox{\textwidth}{!}{%
\begin{tabular}{@{}llcccccc@{}}
\toprule
Frozen VLM / Competitor 3D Agent & Type / Inventory & Pure RGB & Auto +OBB & \textbf{Vernier3D / Agent} & $\Delta$ [95\% CI]$^\star$ & Calls & Per-Task (Sz / Abs / Rel / Rm) \\
\midrule
Gemini 3.8 Flash & Closed / ScanNet & 49.70 & 46.40 & \textbf{79.20} {\tiny[72.1, 86.0]} & \textcolor{vgreen}{+29.50} {\tiny[+19.6, +39.0]} & 1.71 & 74.0 / 83.2 / 96.0 / 63.6 \\
DeepSeek-Flash$^\dagger$ & Closed / ScanNet & 43.00 & 37.10 & \textbf{88.20} {\tiny[83.4, 92.5]} & \textcolor{vgreen}{+45.20} {\tiny[+37.8, +52.9]} & 1.83 & 89.2 / 90.4 / 92.0 / 81.2 \\
Qwen3-VL-8B$^\dagger$ & Open 8B / ScanNet & 37.40 & 37.40 & \textbf{83.30} {\tiny[76.6, 89.3]} & \textcolor{vgreen}{+45.90} {\tiny[+38.2, +53.4]} & 2.02 & 89.6 / 90.4 / 72.0 / 81.2 \\
Qwen3-VL-235B & Open 235B / ScanNet & 33.90 & 33.30 & \textbf{80.60} {\tiny[74.7, 86.2]} & \textcolor{vgreen}{+46.70} {\tiny[+38.8, +53.9]} & 1.18 & 88.4 / 90.4 / 80.0 / 63.6 \\
Llama-4-Maverick$^\dagger$ & Open MoE / ScanNet & 40.00 & 35.30 & \textbf{90.10} {\tiny[85.9, 93.6]} & \textcolor{vgreen}{+50.10} {\tiny[+43.4, +57.1]} & 1.55 & 89.6 / 93.6 / 96.0 / 81.2 \\
GLM-4.6V & Open VLM / ScanNet & 39.00 & 32.30 & \textbf{78.60} {\tiny[71.9, 84.9]} & \textcolor{vgreen}{+39.60} {\tiny[+30.6, +48.6]} & 1.68 & 88.4 / 90.4 / 72.0 / 63.6 \\
Gemma-3-27B & Open 27B / ScanNet & 33.00 & 33.30 & \textbf{81.50} {\tiny[76.1, 86.7]} & \textcolor{vgreen}{+48.50} {\tiny[+40.8, +56.4]} & 1.76 & 88.0 / 90.4 / 84.0 / 63.6 \\
\midrule
Llama-4-Maverick (\emph{Zero-GT})$^\dagger$ & Open MoE / OF3D+S200 & 40.00 & -- & \textbf{75.50} {\tiny[68.4, 82.3]} & \textcolor{vgreen}{+35.50} {\tiny[+26.4, +45.1]} & 1.53 & 68.0 / 68.8 / 84.0 / 81.2 \\
DeepSeek-Flash (\emph{Zero-GT})$^\dagger$ & Closed / OF3D+S200 & 43.00 & 65.80 & \textbf{72.60} {\tiny[65.3, 79.5]} & \textcolor{vgreen}{+29.60} {\tiny[+20.2, +39.2]} & 1.66 & 70.0 / 67.2 / 72.0 / 81.2 \\
Qwen3-VL-8B (\emph{Zero-GT})$^\dagger$ & Open 8B / OF3D+S200 & 37.40 & -- & \textbf{66.30} {\tiny[57.6, 75.0]} & \textcolor{vgreen}{+28.90} {\tiny[+19.3, +38.3]} & 1.75 & 61.6 / 58.4 / 64.0 / 81.2 \\
Qwen2.5-VL-7B (\emph{Local Zero-GT})$^\dagger$ & Local 7B / OF3D+S200 & 20.10 & 50.40 & \textbf{61.80} {\tiny[54.4, 69.3]} & \textcolor{vgreen}{+41.70} {\tiny[+30.9, +53.4]} & 1.76 & 66.8 / 47.2 / 52.0 / 81.2 \\
\midrule
\multicolumn{8}{@{}l}{\emph{Head-to-Head Published Competitor 3D Agent Frameworks (Identical 100 Qs, Frozen DeepSeek-Flash; $\Delta^\star{=}\text{V3D}{-}\text{Comp.}$)}} \\
Agent3D-Zero~\cite{agent3dzero} & Active BEV SoLP & -- & -- & 32.10 {\tiny[24.1, 40.0]} & \textcolor{vgreen}{+56.10} {\tiny[+46.5, +65.5]} & 1.00 & 58.4 / 44.0 / 24.0 / \phantom{0}2.0 \\
VADAR~\cite{vadar} & Dyn.\ API / ScanNet & -- & -- & 36.50 {\tiny[28.8, 44.2]} & \textcolor{vgreen}{+51.70} {\tiny[+44.4, +59.2]} & 1.00 & 21.6 / 41.6 / 80.0 / \phantom{0}2.8 \\
SpaceTools~\cite{spacetools} & O3D-OBB+Code / ScanNet & -- & -- & 53.10 {\tiny[45.2, 60.9]} & \textcolor{vgreen}{+35.10} {\tiny[+25.7, +44.3]} & 1.78 & 31.2 / 43.2 / 80.0 / 58.0 \\
VADAR~\cite{vadar} & Dyn.\ API / OF3D+S200 & -- & -- & 51.50 {\tiny[41.2, 61.6]} & \textcolor{vgreen}{+21.10} {\tiny[+13.7, +28.9]} & 1.00 & 68.8 / 62.0 / 64.0 / 11.2 \\
SpaceTools~\cite{spacetools} & O3D-OBB+Code / OF3D+S200 & -- & -- & 60.10 {\tiny[50.8, 69.1]} & \textcolor{vgreen}{+12.50} {\tiny[+4.7, +20.4]} & 1.75 & 67.6 / 62.8 / 64.0 / 46.0 \\
\bottomrule
\end{tabular}%
}}
\par\smallskip{\scriptsize\raggedright $^\star$Top/Mid: V3D$-$Pure; Bottom: V3D$-$Comp. $^\dagger$Tail-adaptive ASDD + full-room occupancy (failures scored 0.0; paired \texttt{SOR+Q-OBB} in Table~\ref{tab:app_vlm_full}).\par}
\end{table*}

Three observations emerge:
(1)~\emph{Instrument design matters more than VLM scaling.} Under 2\% floaters, raw OBB tools (and static \texttt{Text-Box} lists, Table~\ref{tab:app_vlm_full}) degrade VLMs below Pure RGB, and scaling Qwen3-VL $29\times$ ($8\text{B}\to 235\text{B}$) adds zero pure-vision accuracy. Pairing frozen VLMs with Vernier3D lifts all seven models by $+29.5$--$50.1$\,pp in 1.2--2.0 calls (Llama-4 90.1\%, DeepSeek 88.2\%, open 8B Qwen3 83.3\%---exceeding Pure Gemini~3.8 by $+33.6$\,pp at \$0.04/100 Qs).
(2)~\emph{Zero-GT feasibility and upstream recall bottleneck.} Paired with 200-class \texttt{OF3D+S200}, Vernier3D improves all four VLMs by $+28.9$--$41.7$\,pp with zero GT masks---reaching 75.5\% on Llama-4 ($+2.7$\,pp over \texttt{SOR+Q-OBB}) and 61.8\% on offline RTX~4090 Qwen2.5-VL-7B---though upstream missed detections still leave a $\sim$15\,pp gap (Table~\ref{tab:app_vlm_full}).
(3)~\emph{Comparison with published 3D agents.} Under identical inputs and DeepSeek-Flash (Appendix~\ref{app:competitors}), Vernier3D improves over Agent3D-Zero~\cite{agent3dzero} ($+56.1$\,pp), official VADAR~\cite{vadar} ($+51.7 / +21.1$\,pp despite 97\%--98\% execution), and NVIDIA SpaceTools~\cite{spacetools} ($+35.1 / +12.5$\,pp, winning 4/4 zero-GT subtasks), as active views lack metric scale and untrimmed boxes inherit floater and area error.

\subsection{Sub-Parts, Passability, Visual Repair, and Cross-Domain Checks}
\label{sec:exp_ablations}

\begin{figure}[!b]
\centering
\includegraphics[width=\columnwidth]{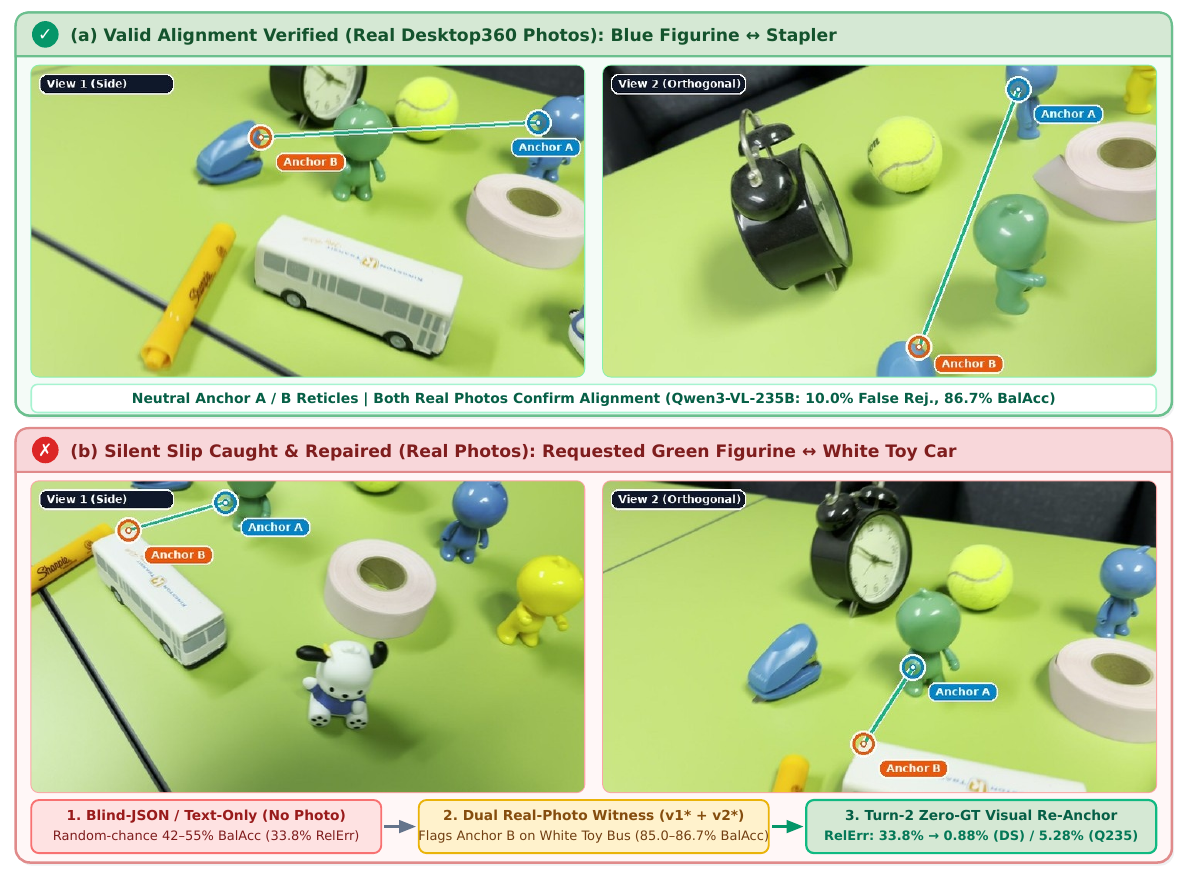}
\caption{DesktopObjects360 (SplatSeg-360) real-photo audit and Turn-2 repair~\cite{sun2025pointgauss} with neutral \texttt{Anchor A}/\texttt{B} reticles. (a)~Valid alignment (Qwen3-235B: 10.0\% false rej., 86.7\% BalAcc). (b)~Silent slip caught by dual views; re-anchoring cuts error from 33.8\% to 0.88\% (DeepSeek) / 5.28\% (Qwen3-235B).}
\label{fig:audit_gallery}
\end{figure}

\begin{table*}[!t]
\caption{Real ScanNet sub-part metrology, 60-corridor passability, and end-to-end all-5-PVMI VLM benchmark (2\% floaters; independent clean-mesh GT across 100 chairs, 60 desks, and 60 corridors).}
\label{tab:subpart_5pvmi}
\centering
\begin{minipage}[t]{0.48\textwidth}
\centering
{\scriptsize
\setlength{\tabcolsep}{2.4pt}
\resizebox{\linewidth}{!}{%
\begin{tabular}{@{}lccccc@{}}
\toprule
\multicolumn{6}{@{}l}{\emph{(a) Sub-Part MAE (cm $\downarrow$) \& 60-Corridor Sweep GT}} \\
Method (2\% Floaters) & Seat$\downarrow$ & Desk$\downarrow$ & Fit65\%$\uparrow$ & BalAcc$\uparrow$ & False-Pass$\downarrow$ \\
\midrule
Whole-Object OBB & 60.85 & 62.73 & 28.3 & 63.3\% & 10.0\% \\
SOR + Q-OBB (Whole-Box) & 37.83 & 52.06 & 33.3 & 63.3\% & 46.7\% \\
RANSAC Multi-Plane (Masked) & 4.44 & \textbf{2.89} & \textbf{90.0} & -- & -- \\
Vernier3D Standalone (Zero-Mask) & 8.88 & 5.03 & 80.0 & \textbf{83.3\%}$^*$ & 33.3\% \\
\textbf{Vernier3D + \texttt{datum\_refiner}} & \textbf{1.52}$^\dagger$ & \textbf{2.89} & 86.7 & \textbf{83.3\%}$^*$ & 33.3\% \\
\bottomrule
\end{tabular}%
}}
\end{minipage}
\hfill
\begin{minipage}[t]{0.50\textwidth}
\centering
{\scriptsize
\setlength{\tabcolsep}{2.4pt}
\resizebox{\linewidth}{!}{%
\begin{tabular}{@{}lccccc@{}}
\toprule
\multicolumn{6}{@{}l}{\emph{(b) Autonomous VLMs Exposing All 5 PVMI Tools ($n{=}60$)}} \\
VLM / Agent Suite & Overall [95\% CI] & $\Delta$ vs.\ SOR & Seat & DeskFit & Corridor \\
\midrule
DeepSeek-Fl.\ (Pure / SpaceTools) & 63.0 / 60.7 & -- / $-4.0$ & 89.0 / 87.0 & 50.0 / 65.0 & 50.0 / 30.0 \\
DeepSeek-Fl.\ (Auto+SOR+Q-OBB) & 64.7 {\tiny[54.3, 74.3]} & -- & 89.0 & 60.0 & 45.0 \\
\textbf{DeepSeek-Fl.\ (+Vernier3D 5-PVMI)} & \textbf{91.7} {\tiny[84.3, 98.3]} & \textcolor{vgreen}{+27.0} & \textbf{100.0} & \textbf{100.0} & \textbf{75.0} \\
\midrule
Llama-4-Mav.\ (Pure / SpaceTools) & 58.8 / 38.8 & -- / $-11.5$ & 86.5 / 36.5 & 50.0 / 50.0 & 40.0 / 30.0 \\
Llama-4-Mav.\ (Auto+SOR+Q-OBB) & 50.3 {\tiny[38.4, 65.0]} & -- & 41.0 & 60.0 & 50.0 \\
\textbf{Llama-4-Mav.\ (+Vernier3D 5-PVMI)} & \textbf{91.7} {\tiny[84.3, 98.3]} & \textcolor{vgreen}{+41.3} & \textbf{100.0} & \textbf{100.0} & \textbf{75.0} \\
\bottomrule
\end{tabular}%
}}
\end{minipage}
\par\smallskip{\scriptsize\raggedright $^\dagger$Coarse 1.98$\to$1.52\,cm; triggered 16\%: 7.38$\to$4.49\,cm. $^*$Real \texttt{clearance\_sweeper} (F1 85.7\%, Margin MAE 5.87\,cm).\par}
\end{table*}

\begin{table}[!b]
\caption{SplatSeg-360 DesktopObjects360 real-photo audit and Turn-2 repair ($n{=}60$; \citealp{sun2025pointgauss}; raw slip error 33.8\%). Full 4-VLM audit and viewpoint ablation in Table~\ref{tab:app_audit_full}.}
\label{tab:audit_compact}
\centering
{\scriptsize
\setlength{\tabcolsep}{3.0pt}
\resizebox{\columnwidth}{!}{%
\begin{tabular}{@{}lcccc@{}}
\toprule
& \multicolumn{2}{c}{Qwen3-VL-235B} & \multicolumn{2}{c}{DeepSeek-Flash} \\
\cmidrule(lr){2-3}\cmidrule(lr){4-5}
Audit Condition & BalAcc\%$\uparrow$ & RelErr\%$\downarrow$ & BalAcc\%$\uparrow$ & RelErr\%$\downarrow$ \\
\midrule
Always-Reject (50/50) & 50.0 & -- & 50.0 & -- \\
Blind-JSON / Text-Only & 46.7 / 45.0 & 33.8 / 33.8 & 50.0 / 53.3 & 33.8 / 33.8 \\
Random Real Photo & 63.3 & 7.55 & 60.0 & 3.02 \\
Visibility-Only ($\gamma{=}0$) & 76.7 & 11.7 & 76.7 & 1.39 \\
\textbf{Parallax Dual [$v_1^*,v_2^*$]} & \textbf{86.7} & \textbf{5.28} & \textbf{85.0}$^\ddagger$ & \textbf{0.88}$^\ddagger$ \\
\bottomrule
\end{tabular}%
}}
\par\smallskip{\scriptsize\raggedright $^\ddagger$Stitched dual banner: 86.7\% BalAcc, 0.83\% RelErr; parallax $\Phi(v)$ cuts foreshortening $|\cos|$ to 0.369 in 6.3\,ms.\par}
\end{table}

\paragraph{Sub-Part Metrology, Passability, and All-5-PVMI Agents.}
Table~\ref{tab:subpart_5pvmi} directly tests Failure Mode~1 on 2\%-floater ScanNet rooms against independent clean-mesh ground truth. Whole-object \texttt{SOR+Q-OBB} fails on every task (37.8\,cm chair-seat MAE, 52.1\,cm desk-clearance MAE, and a safety-critical 46.7\% corridor false-pass rate). Plug-in ASDD + \texttt{datum\_refiner} cuts chair-seat MAE to 1.52\,cm ($2.9\times$ below masked RANSAC; $24.9\times$ below \texttt{SOR+Q-OBB}, cutting MAE from 7.38 to 4.49\,cm on the 16\% triggered subset), matches RANSAC on desk clearance (2.89\,cm), and lifts 60-corridor BalAcc to 83.3\% ($+20.0$\,pp via \texttt{clearance\_sweeper}, achieving 85.7\% F1 and 5.87\,cm margin MAE by distinguishing \texttt{OCCUPIED} from \texttt{UNKNOWN} space). Exposing all five PVMI tools (Table~\ref{tab:subpart_5pvmi}b), DeepSeek-Flash and Llama-4 invoke \texttt{datum\_refiner} (40/40) and \texttt{clearance\_sweeper} (20/20) to reach 91.7\%, beating \texttt{SOR+Q-OBB} ($+27.0/+41.3$\,pp) and SpaceTools ($+31.0/+52.8$\,pp).

\paragraph{Visual-Witness Verification, Calibration, and Generalization.}
On 60 DesktopObjects360 real-photo trials from SplatSeg-360 (Table~\ref{tab:audit_compact}, Figure~\ref{fig:audit_gallery}), blind JSON and text reports sit at random-chance 45\%--53\% BalAcc (33.8\% error). Native-resolution dual parallax views---cutting foreshortening $|\cos|$ to 0.369 in 6.3\,ms---beat both random ($+23$--$25$\,pp) and visibility-only ($\gamma{=}0$, $+8$--$10$\,pp) photos, lifting frontier VLMs to 85.0\%--86.7\% BalAcc (passing native pairs rather than stitched banners lifts Qwen3-235B $+18.4$\,pp) and enabling zero-GT Turn-2 repair (up to $40\times$ lower slip error, 0.88\%), whereas compact 7B--8B VLMs and sparse point-splats motivate adaptive gating onto real or dense views (Table~\ref{tab:app_audit_full}, Appendix~\ref{app:notes}). Across domains (Figure~\ref{fig:gallery}), scene-split conformal calibration restores nominal $\sim$94\% coverage indoors (ScanNet: 55.3\%$\to$94.3\%) and outdoors (KITTI-360: 82.2\%$\to$94.1\%; Table~\ref{tab:app_kitti_abl}b); on unmodified-GT KITTI-360 LiDAR (Table~\ref{tab:app_kitti_abl}a), Vernier3D cuts OBB gap MAE by $7$--$9\times$ ($99.7$--$150.7\to 14.2$--$17.3$\,cm) and beats \texttt{SOR} at 0\%--1\% noise; standalone ASDD indexes ScanNet rooms in 1.79\,s ($591\times$ compression) and strips 46.6\%--62.9\% natural floaters from SplatSeg-360 Vehicles360 2DGS streets in 2.1--2.6\,s (with 0.92\,cm MAE and 20/20 occlusion checks on MetriClear-Synth; Appendix~\ref{app:notes}). Full ablations (Table~\ref{tab:app_kitti_abl}c) confirm each stage's impact---notably tail-adaptive trimming ($+10.6$\,pp on 3DGS) and 2D occupancy ($+15.2$\,pp on ScanNet) with $<0.61$\,pp sensitivity across $0.04$--$0.10$\,m voxels.

\section{Discussion, Limitations, and Conclusion}
\label{sec:conclusion}

\paragraph{Discussion and Operating Regimes.}
Our central finding is that wrapping human-centric 3D perception around VLM agents creates a structural metrology gap---and that designing instruments specifically for agent consumption offers a practical path forward. Across our evaluations, this paradigm matters most in four regimes where box abstractions break down:
(i)~\emph{real 3DGS segmentors}, where semi-transparent halos decouple mIoU from metrology ($+12.0$\,pp over \texttt{SOR+Q-OBB} on 5/5 SplatSeg-360 models at $15.9\times$ speed);
(ii)~\emph{sub-part geometry and passability}, where trimmed datums cut chair-seat MAE to 1.52\,cm ($2.9\times$ below RANSAC; $24.9\times$ below \texttt{SOR+Q-OBB}), lift corridor BalAcc by $+20.0$\,pp, and raise 5-PVMI VLM accuracy by $+27.0$--$41.3$\,pp;
(iii)~\emph{visual verification}, where dual parallax witnesses lift real-photo BalAcc from 42\%--55\% to 85.0\%--86.7\% (up to $40\times$ lower slip error); and
(iv)~\emph{3D agents}, improving $+12.5$--$56.1$\,pp over SpaceTools, VADAR, and Agent3D-Zero.
Equally importantly, our study clarifies when simple baselines already suffice: on dense whole-object point clouds without sub-parts or clearances, \texttt{SOR+Q-OBB} matches Vernier3D within 0.6--2.7\,pp (though Vernier3D runs $5.1\times$ faster and wins clean ScanNet, 0\%--1\% LiDAR, and peak Zero-GT Llama-4 at 75.5\%; Table~\ref{tab:app_vsi_full}). Decoupling perception from metrology also enables orthogonal upgrades---swapping PTv3-20 (43.6\%) for \texttt{OF3D+S200} (75.5\%) or changing VLMs transfers gains with zero retraining.

\paragraph{Limitations.}
As an initial step toward agent-centric 3D metrology, Vernier3D faces clear limits: (1)~uncalibrated SfM and 2DGS scenes need an external scale reference; (2)~zero-GT \texttt{OF3D+S200} hits 61.8\%--75.5\% across four VLMs ($\sim$15\,pp gap from missed small or occluded objects); (3)~compact 7B--8B VLMs lag on two-image audits (51.7\% vs.\ 86.7\% BalAcc), requiring adaptive gating; (4)~on sparse 2\%--5\% LiDAR, voxel gating slightly erodes thin bumper tips (1--6\,cm behind SOR); and (5)~dynamic 4D scenes remain future work. Addressing these via metric depth priors, stronger open-vocab detectors, and distilled verifiers is a natural next step.

\paragraph{Conclusion.}
This paper highlights an overlooked bottleneck in 3D VLM agents---the mismatch between human-centric 3D segmentation and agent-centric 3D metrology---and presents Vernier3D as a concrete, training-free starting point toward resolving it. While open limitations remain, pairing trimmed surface datums, analytical instruments, and visual verification offers an auditable foundation for embodied spatial reasoning.

% Acknowledgements should only appear in the accepted version.
% \section*{Acknowledgements}
% We thank ...

\section*{Impact Statement}
This paper presents work aimed at advancing verifiable, metric 3D spatial reasoning for vision-language agents across RGB-D, LiDAR, and 3D/2D Gaussian Splatting scenes. By pairing analytical surface-datum metrology with calibrated uncertainty intervals, occlusion advisories, and visual verification overlays, Vernier3D can improve the reliability and inspectability of embodied AI, robotics clearance checking, and indoor/urban spatial analysis. At the same time, downstream users in safety-critical physical deployments (such as autonomous navigation or robotic manipulation) should account for uncalibrated sensor scale, unseen occluded geometry, and compact-VLM verification limits, retaining hardware safety margins and human oversight.

\bibliography{references}
\bibliographystyle{icml2027}

%%%%%%%%%%%%%%%%%%%%%%%%%%%%%%%%%%%%%%%%%%%%%%%%%%%%%%%%%%%%%%%%%%%%%%%%%%%%%%%
% APPENDIX (Single-PDF submission as required by ICML 2027)
%%%%%%%%%%%%%%%%%%%%%%%%%%%%%%%%%%%%%%%%%%%%%%%%%%%%%%%%%%%%%%%%%%%%%%%%%%%%%%%
\newpage
\appendix
\onecolumn
\section{Complete Hyperparameters and Implementation Details}
\label{app:hparams}
Table~\ref{tab:supp_hparams} lists every fixed hyperparameter used across ASDD (Equation~\eqref{eq:asdd_energy}), the PVMI uncertainty proxy (Equation~\eqref{eq:uncertainty}), and Parallax-Optimal Visual-Witness selection (Equations~\eqref{eq:witness_score}--\eqref{eq:orth_view}). All experiments ran on a single NVIDIA RTX~4090 (24\,GB VRAM) and a 16-core CPU ($<4$\,GB host RAM per scene). Point-to-datum compression ($591.4\times$) is defined as mean raw input points per ScanNet room ($90.6\text{k}$) divided by mean output functional datums ($153.2$).

\begin{table}[ht]
\caption{Complete Vernier3D hyperparameters for unified indoor (ScanNet RGB-D, SplatSeg-360 DesktopObjects360/Residence360 3DGS, Vehicles360 2DGS) and outdoor (KITTI-360 LiDAR) settings.}
\label{tab:supp_hparams}
\begin{center}
\begin{small}
\begin{tabular}{@{}lll@{}}
\toprule
Module & Parameter & Default Value / Physical Rule \\
\midrule
ASDD Stage 1 & Coherence voxel size $v$ & $0.06$\,m (ScanNet), $0.015\cdot D_{\text{scene}}$ (3DGS), $0.22$\,m (LiDAR) \\
ASDD Stage 1 & Min 26-nbr count $c_{\min}$ & $5$ surfels (auto-capped at $\max(2, N/15)$) \\
ASDD Stage 1 & Opacity / hysteresis gate & $\alpha_{\min}=0.25$, $\tau_{\text{coh}}=0.18$ + 26-conn.\ boundary recovery \\
ASDD Stage 2 & Region growing tolerances & $\theta_{\text{grow}}=24^\circ$, $\tau_p=0.06$\,m, $\tau_f=0.55$ (guides Eq.~\eqref{eq:asdd_energy}) \\
ASDD Stage 3a & Coherent component guard & 26-conn.\ voxel $1.85v$; keep dominant + parts $\ge 18\%$ mass \\
ASDD Stage 3b & Tail-adaptive SVD trim & $\rho_{\text{clean}}=2.9$, $\rho_{\text{bleed}}=4.0$, $\eta=2.2$, unified $\kappa=2.4$ \\
ASDD Stage 3 & Global scale term $\sigma_{\text{scale}}$ & $0.005$ ($0.5\%$ calibrated sensor scale proxy) \\
ASDD Stage 4 & Topology thresholds & \texttt{SUPPORTS} $0.06$\,m, \texttt{ADJACENT} $0.08$\,m, \texttt{OPPOSING} $\cos\le -0.75$ \\
PVMI & $k$-Median caliper / extent & Point-disjoint $k=3$ pairs; tail-adaptive $[0.5\%, 99.5\%]$ / $[1\%, 99\%]$ \\
PVMI Sweeper & Discrete sweep resolution & $3$\,cm voxel grid, 2 XY orientations ($0^\circ, 90^\circ$) \\
Witness Eqs.~\eqref{eq:witness_score}--\eqref{eq:orth_view} & Parallax score $(\gamma, s^*, \sigma_s, \beta)$ & $\gamma=0.85$, $s^*=0.35$, $\sigma_s=0.65$, $\beta=0.75$ \\
\bottomrule
\end{tabular}
\end{small}
\end{center}
\end{table}

\section{Exact VLM API Identifiers, Latency, Tokens, and Cost}
\label{app:models}
Table~\ref{tab:supp_models} documents exact API model IDs, episode counts (strictly 100/100 in the main autonomous suite), mean tool calls, tool-call syntax validity (distinct from episode validity), wall-clock latency, estimated input+output tokens per query, and estimated USD cost per 100 queries (December 2026 public API pricing, temperature $0.0$, maximum 6 turns).

\begin{table}[ht]
\caption{Exact VLM API/model identifiers, latency, token budget, and USD cost (8 frozen VLMs; $n=100$, all 4 metric tasks, temperature $0.0$).}
\label{tab:supp_models}
\begin{center}
\begin{small}
\begin{tabular}{@{}llcccccc@{}}
\toprule
Model & Exact API / Model ID & Ep. & Calls & Syntax & Lat. & Tok (In+Out) & \$/100Q \\
\midrule
Gemini 3.8 Flash & \texttt{gemini-3.8-flash} & 100 & 1.71 & 100.0\% & 12.5\,s & 3057+312 & \$0.346 \\
DeepSeek-Flash & \texttt{deepseek-flash} & 100 & 1.83 & 91.3\% & 0.4\,s & 3085+320 & \$0.052 \\
Qwen3-VL-8B & \texttt{qwen/qwen3-vl-8b-instruct} & 100 & 2.02 & 100.0\% & 1.3\,s & 3189+333 & \$0.042 \\
Qwen3-VL-235B & \texttt{qwen/qwen3-vl-235b-a22b-instruct} & 100 & 1.18 & 100.0\% & 1.8\,s & 2691+344 & \$0.122 \\
Llama-4-Maverick & \texttt{meta-llama/llama-4-maverick} & 100 & 1.55 & 100.0\% & 1.8\,s & 2974+414 & \$0.078 \\
GLM-4.6V & \texttt{z-ai/glm-4.6v} & 100 & 1.68 & 100.0\% & 4.4\,s & 3037+419 & \$0.129 \\
Gemma-3-27B & \texttt{google/gemma-3-27b-it} & 100 & 1.76 & 100.0\% & 1.7\,s & 3092+331 & \$0.038 \\
\midrule
Qwen2.5-VL-7B$^*$ & \texttt{Qwen/Qwen2.5-VL-7B-Instruct} & 100 & 1.76 & 89.2\% & Local & -- & \$0.000 \\
\bottomrule
\end{tabular}
\end{small}
\end{center}
{\scriptsize $^*$Offline single-GPU RTX~4090 run on Zero-GT \texttt{OF3D+S200} (99/100 parsed; 1 failed episode scored 0.0).}
\end{table}

\section{Strong Classical Baselines and Point-Level Diagnostics}
\label{app:diagnostics}
Table~\ref{tab:supp_diag} reports point-level true-inlier retention (TP\%), outlier removal (FP\%), mean axis-aligned boundary displacement (cm), and per-instance runtime (ms) across all 88 ScanNet rooms under 80.5\%-mIoU boundary bleed, alongside unmodified-GT KITTI-360 car-length MAE (cm). On boundary bleed, Vernier3D retains 97.25\% of true inliers while removing 67.75\% of coherent bleed points (vs.\ 54.39\% SOR and 55.29\% ROR+LCC) with the lowest boundary displacement (12.17\,cm) while running $5.1\times$ faster than SOR (9.64 vs.\ 49.18\,ms/inst); the slightly higher \texttt{SzMAE} (19.7 vs.\ 14.9\,cm in Table~\ref{tab:vsi_scannet}) reflects mild corner smoothing from coherent-core trimming, whereas \texttt{AbsMAE} drops from 27.6 to 21.6\,cm. On sparse single-sided KITTI-360 LiDAR scans (Table~\ref{tab:app_kitti_abl}a and Table~\ref{tab:supp_diag}), thin half-shell bumper tips can have low local voxel-neighbor density and resemble isolated edge points to coherence gating, giving $k$-NN \texttt{SOR} a 1--6\,cm advantage on 2\%--5\% car gaps and car length.

\begin{table}[ht]
\caption{Point-level filter diagnostics across 88 ScanNet rooms (80.5\% boundary bleed) and unmodified-GT KITTI-360 car-length MAE (cm).}
\label{tab:supp_diag}
\begin{center}
\begin{small}
\begin{tabular}{@{}lcccccc@{}}
\toprule
& \multicolumn{4}{c}{ScanNet 80.5\% Boundary Bleed} & \multicolumn{2}{c}{Unmod.-GT KITTI Len (cm)} \\
\cmidrule(lr){2-5}\cmidrule(lr){6-7}
Method & TP Ret.\% & FP Rem.\%$\uparrow$ & BDisp$\downarrow$ & Time$\downarrow$ & 0\% Raw & 5\% Out. \\
\midrule
OBB-Box & 100.0 & 0.0 & 26.8\,cm & 0.2\,ms & 35.56 & 83.88 \\
SOR + Q-OBB & 99.96 & 54.39 & 15.21\,cm & 49.18\,ms & \textbf{13.92} & \textbf{8.96} \\
ROR + LCC & 97.71 & 55.29 & 14.33\,cm & 11.10\,ms & 14.68 & 14.17 \\
\textbf{Vernier3D (Ours)} & 97.25 & \textbf{67.75} & \textbf{12.17\,cm} & \textbf{9.64\,ms} & 15.42 & 15.27 \\
\bottomrule
\end{tabular}
\end{small}
\end{center}
\end{table}

\section{Autonomous Multi-Turn Tool Scope and Execution Rules}
\label{app:tools}
In the VSI-Bench autonomous benchmark (Table~\ref{tab:vlm_live}; 4 tasks: \texttt{ObjSize}, \texttt{AbsDist}, \texttt{RelDist}, \texttt{RoomSz}), the VLM is exposed to the three directly applicable PVMI instruments plus \texttt{final\_answer}:
\begin{itemize}
  \item \texttt{extent\_gauge(\{"ids": [int, ...]\})} $\to$ per-ID longest extent (cm), median, $\text{CI}_{95}$, and \texttt{bound\_type}.
  \item \texttt{surface\_caliper(\{"ids\_a": [...], "ids\_b": [...]\})} $\to$ $k$-median surface distance (m), $\text{CI}_{95}$, ray-obstruction check, and live-rendered Parallax-Optimal Visual Witness PNG(s).
  \item \texttt{room\_footprint(\{\})} $\to$ hole-filled 2D occupancy floor area ($\text{m}^2$), $\text{CI}_{95}$, and top-down calibrated orthographic metric blueprint ($1.0$\,m grid).
  \item \texttt{final\_answer(\{"answer": number | "A"|"B"|"C"|"D"\})} $\to$ terminates the episode.
\end{itemize}
The remaining two PVMI operators---\texttt{clearance\_sweeper} (rigid-body corridor passability) and \texttt{datum\_refiner} (on-demand local sub-part splitting)---are evaluated both geometrically against independent clean-ScanNet ground truth (100 chairs, 60 desks, 60 corridors) and end-to-end inside a full 5-PVMI autonomous multi-turn VLM benchmark ($n=60$, Table~\ref{tab:subpart_5pvmi} in Section~\ref{sec:exp_ablations}), where both DeepSeek-Flash and Llama-4-Maverick autonomously invoke \texttt{datum\_refiner} (40/40) and \texttt{clearance\_sweeper} (20/20). If a model emits invalid tool syntax, a schema-error message is appended without terminating; if the 6-turn budget is exhausted without \texttt{final\_answer}, a final synthesis prompt forces a numeric/MCQ answer flagged \texttt{budget\_exhausted} (or scored 0.0 on API failure). Algorithm~\ref{alg:vernier} summarizes the complete closed-loop agent execution flow.

\begin{algorithm}[ht]
\caption{Vernier3D Closed-Loop Agent Metrology}
\label{alg:vernier}
\begin{algorithmic}[1]
  \raggedright
  \STATE {\bfseries Input:} Oriented surfel scene $\mathcal{S}$, calibrated cameras $\mathcal{V}$, query $q$, tolerance $\tau$, turn budget $T$.
  \STATE {\bfseries Output:} Answer $\hat{y}$, calibrated $\text{CI}_{95}$, visual trace $\mathcal{W}$, audit status flag.
  \STATE $(\mathcal{D}, \mathcal{G}) \leftarrow \text{ASDD}(\mathcal{S})$ \COMMENT{coherence gate + connected guard + tail-adaptive core trim}
  \STATE Initialize context $\mathcal{C}_0$ with compact datum table $\mathcal{D}$ and orthographic blueprint slice.
  \FOR{$t = 1$ {\bfseries to} $T$}
    \STATE Frozen VLM proposes $a_t \in \text{PVMI} \cup \{\texttt{conclude}\}$.
    \IF{$a_t = \texttt{conclude}$}
      \STATE {\bfseries return} $(\hat{y}, \text{CI}_{95}, \mathcal{W}, \texttt{audited})$.
    \ENDIF
    \IF{$a_t$ is schema-invalid}
      \STATE Append schema error to $\mathcal{C}_t$; continue to next turn.
    \ENDIF
    \STATE $\text{rep}_t \leftarrow \text{ExecutePVMI}(a_t, \mathcal{D}, \mathcal{G})$ \COMMENT{core distance + uncertainty proxy Eq.~\eqref{eq:uncertainty}}
    \STATE $(v_1^*, v_2^*) \leftarrow \text{WitnessSelector}(\text{rep}_t, \mathcal{V})$ \COMMENT{parallax-optimal dual views Eqs.~\eqref{eq:witness_score}--\eqref{eq:orth_view}}
    \STATE Render jaws, caliper line, and $\text{CI}_{95}$ onto $(v_1^*, v_2^*)$.
    \IF{$\text{rep}_t.\text{CI}_{95}$ crosses $\tau$ \OR $\text{bound\_type} \neq \texttt{exact}$}
      \STATE Append \texttt{REFINEMENT\_ADVISORY} to observation.
    \ENDIF
    \STATE Append $(\text{rep}_t, v_1^*, v_2^*)$ to $\mathcal{W}$; VLM inspects jaw alignment.
  \ENDFOR
  \STATE {\bfseries return} forced final synthesis $(\hat{y}, \text{CI}_{95}, \mathcal{W}, \texttt{budget\_exhausted})$.
\end{algorithmic}
\end{algorithm}

\section{Methodological Notes, Metrics, and Extended Diagnostics}
\label{app:notes}
\paragraph{Official VSI-Bench Metrics and Ground-Truth Conventions.}
Following VSI-Bench~\cite{vsibench}, numerical tasks (\texttt{ObjSize}, \texttt{AbsDist}, \texttt{RoomSz}) are scored by Mean Relative Accuracy (MRA) averaged over relative-error thresholds $\theta\in\{0.50,0.55,\ldots,0.95\}$: $\text{MRA}=\frac{1}{10}\sum_\theta \mathbb{I}(|\hat{y}-y|/|y|<1-\theta)$, while \texttt{RelDist} is scored by 4-way multiple-choice accuracy. VSI-Bench defines object size via annotated bounding boxes, inter-object distance via box-interior sampling, and room area via 2D Alpha Shapes. Neural point-cloud segmentors ran natively on an RTX~4090 at 95\,ms/scene (PTv3), 57\,ms (Sonata), and 68\,ms (Utonia).

\paragraph{SplatSeg-360 3DGS Evaluation Protocol.}
Table~\ref{tab:real_3dgs_seg} evaluates five published 3DGS segmentation baselines on the SplatSeg-360 benchmark~\cite{sun2025pointgauss}, which contains four subsets---Residence360, Campus360, Vehicles360, and DesktopObjects360---where Vehicles360 source images originate from the NeRDS 360 dataset~\cite{irshad2023neo360} and Residence360 and Campus360 originate from the UrbanScene3D dataset~\cite{lin2022urbanscene3d}. Specifically, we evaluate all five methods on their saved 3D instance predictions across the 11 publicly released DesktopObjects360 (6 scenes) and Residence360 (5 scenes) benchmarks without adding synthetic noise. Because COLMAP-reconstructed 3DGS scenes are defined up to a scene-specific scale factor, both size and inter-object gap metrics are evaluated as scale-invariant relative accuracy (MRA) and relative error (\%) against each scene's ground-truth instance point set (shared detected IDs per model: 85--91 instances, 283--327 non-touching pairs with gap $\ge 0.01 D_{\text{scene}}$). We verify rankings against both clean-core GT (Table~\ref{tab:real_3dgs_seg}) and completely unmodified raw GT, with Vernier3D outperforming \texttt{SOR+Q-OBB} and \texttt{ROR+LCC} under both protocols.

\paragraph{Scope of Analytical Proxies and Visibility Warnings.}
In ASDD Stage~2, Equation~\eqref{eq:asdd_energy} serves as the design objective guiding greedy curvature-seeded region growing with merge tolerances $(\theta_{\text{grow}}, \tau_p, \tau_f)$ rather than a globally solved discrete optimization. In Stage~3, \texttt{occluded\_axes} provides a local camera-visibility lower-bound advisory rather than a formal global lower-bound proof. In Equation~\eqref{eq:uncertainty}, $\delta_\ell$ is a first-order geometric uncertainty proxy (excluding semantic mis-grounding) calibrated empirically via held-out scene-split conformal scaling. On KITTI-360 (6 blocks, 135 car pairs within 0.3--25\,m), we use 6-fold leave-one-block-out split conformal calibration ($n_{\text{cal}}\ge 91$ pairs/fold), ensuring the finite-sample rank $\lceil(n_{\text{cal}}+1)(1-\alpha)\rceil \le n_{\text{cal}}$ is strictly valid at both 90\% (91.1\% coverage, 94.4\,cm width) and 95\% (94.1\% coverage, 138.9\,cm width) nominal levels.

\paragraph{Visual-Witness Resolution Ablation and Sparse Point-Splat Comparison.}
In the 60-trial DesktopObjects360 real-photograph audit from SplatSeg-360 (Table~\ref{tab:app_audit_full}a), passing the two parallax-optimal views $[v_1^*, v_2^*]$ as two separate native full-resolution images rather than one wide stitched $1288\times 360$ banner increases Qwen3-VL-235B Balanced Accuracy by $+18.4$\,pp ($68.3\%\to 86.7\%$, F1 $55.8\%\to 86.2\%$, RelErr $22.53\%\to 5.28\%$), while DeepSeek-Flash reaches 86.7\% BalAcc / 87.9\% F1 / 0.83\% RelErr stitched and 85.0\% / 86.6\% / 0.88\% native. For comparison against lower-fidelity sparse renders, an additional 80-trial ScanNet point-splat audit achieved 71.9\% F1 on Gemini~3.8 (vs.\ 66.7\% always-reject and 17.8\% Blind-JSON), while sparse splats induced over-rejection on DeepSeek-Flash (93\%--100\% false rejects) and lower F1 on Llama-4-Maverick (37.5\% Dual), confirming that real camera frames or dense 2DGS renders are key for reliable visual verification.

\paragraph{Extended Standalone ASDD, Sub-Part, Corridor Sweeper, and Topology Verification.}
Across 20 ScanNet rooms (mean 90.6k raw points), standalone ASDD runs in 1.79\,s/room at $0.04$\,m voxel consolidation, yielding a mean of 153.2 functional datums/room ($591.4\times$ compression). Against independent clean-geometry ground truth on 2\%-floater ScanNet rooms (Table~\ref{tab:subpart_5pvmi}), plug-in ASDD + \texttt{datum\_refiner} achieves 1.52\,cm seat-height MAE across 100 real chairs (95.8\% MRA; triggered on 16.0\%, cutting triggered-subset MAE from 7.38 to 4.49\,cm, vs.\ 4.44\,cm classical RANSAC and 37.83\,cm \texttt{SOR+Q-OBB}), 2.89\,cm under-desk clearance MAE across 60 real desks/tables (94.2\% MRA, 86.7\% 65\,cm-fit Acc vs.\ 33.3\% \texttt{SOR+Q-OBB}), and 83.3\% BalAcc / 85.7\% F1 / 5.87\,cm margin MAE on 60 balanced real corridors using \texttt{clearance\_sweeper} (vs.\ 63.3\% BalAcc for OBB and \texttt{SOR+Q-OBB}, with 46.7\% false-pass rate for \texttt{SOR+Q-OBB}). Mapping noisy standalone datum-field edges to ScanNet objects across 20 rooms and verifying against clean instance-to-instance contact GT yields 86.4\% precision / 43.2\% recall / 57.6\% F1 on \texttt{ADJACENT} (751 object edges) and 56.2\% precision / 37.6\% recall / 45.0\% F1 on \texttt{SUPPORTS} (363 object edges). On 5 multi-view Vehicles360 2DGS street reconstructions from SplatSeg-360~\cite{irshad2023neo360,sun2025pointgauss} (340k--581k Gaussians), ASDD filters 46.6\%--62.9\% natural low-coherence splats in 2.1--2.6\,s/scene. On MetriClear-Synth (20 unit scenes across 0\%--5\% floaters), Vernier3D achieves 0.92\,cm MAE (vs.\ 50.0\,cm OBB) and 20/20 fit and occlusion-truncation checks.

\section{Competitor 3D Agent Protocol and Complete Autonomous VLM Controls}
\label{app:competitors}
To directly evaluate Vernier3D against published 3D agent architectures from Table~\ref{tab:paradigm} without handicapping competitors via noisy monocular depth, we evaluate three frameworks head-to-head on the exact same 100 VSI-Bench ScanNet questions, exact same 3D scene inputs (Controlled 2\%-floater and Zero-GT \texttt{OneFormer3D+PTv3-ScanNet200}), and identical frozen DeepSeek-Flash VLM:
(1)~Agent3D-Zero~\cite{agent3dzero}: renders a calibrated 1\,m-grid top-down BEV map with numbered camera viewing rays (Set-of-Line Prompting); the VLM selects up to 4 informative camera viewpoints in Turn~1, then answers from the rendered $2\times 2$ active camera views + BEV in Turn~2 (100/100 valid).
(2)~VADAR~\cite{vadar} (official repository \texttt{damianomarsili/VADAR}): runs VADAR's 3-stage Dynamic API Synthesis (\texttt{SignatureAgent} $\to$ \texttt{APIAgent} with unit-test verification $\to$ \texttt{ProgramAgent} + Python execution engine) using VADAR's official prompts bound to 3D scene primitives (\texttt{loc\_objects}, \texttt{get\_bbox\_3d}, \texttt{get\_center\_3d}, \texttt{get\_scene\_bounds}). VADAR autonomously synthesized and unit-tested 4 reusable helpers (\texttt{\_object\_longest\_dim}, \texttt{\_bbox\_distance\_3d}, \texttt{\_room\_floor\_area}, \texttt{\_closest\_object\_id}) and achieved 98/100 (Ctrl) and 97/100 (Zero-GT) program execution success, yet trailed Vernier3D by $+51.7$\,pp (36.5\% vs.\ 88.2\%) and $+21.1$\,pp (51.5\% vs.\ 72.6\%) due to untrimmed bounding-box geometry and box-area room overestimation.
(3)~SpaceTools~\cite{spacetools} (official repository \texttt{NVlabs/SpaceTools-Toolshed}): runs SpaceTools' verbatim \texttt{SYSTEM\_PROMPT} and \texttt{COORDINATE\_CONVENTIONS\_PROMPT} in a 5-turn interactive loop invoking \texttt{BoundingBoxTool} (exact Open3D \texttt{get\_minimal\_oriented\_bounding\_box()}) and \texttt{CodeExecutorTool.exec} (sandboxed Python \texttt{math}/\texttt{numpy}). SpaceTools reached 100/100 valid episodes (1.78/1.75 calls/Q) and 53.1\% Ctrl / 60.1\% Zero-GT, trailing Vernier3D by $+35.1$\,pp and $+12.5$\,pp.

Table~\ref{tab:app_vlm_full} presents the complete autonomous VLM comparison including static \texttt{Text-Box} prompts~\cite{kocour2026structured}, paired \texttt{Auto+SOR+Q-OBB} whole-object controls (where \texttt{SOR+Q-OBB} edges Vernier3D by 0.9--2.7\,pp on 3/4 Zero-GT whole-object models with all paired 95\% CIs spanning zero, while Vernier3D leads controlled average 87.2\% vs.\ 86.0\% and peak Zero-GT Llama-4 at 75.5\% vs.\ 72.8\%), and closed-set Zero-GT PTv3-20 (detailed per-VLM breakdown in Table~\ref{tab:supp_ptv3}).

\begin{table}[ht]
\caption{Complete autonomous multi-turn VLM controls ($n=100$ VSI-Bench ScanNet Qs, all 4 tasks, 59-room clustered 95\% CIs), extending Table~\ref{tab:vlm_live} with \texttt{Text-Box}~\cite{kocour2026structured}, paired \texttt{Auto+SOR+Q-OBB}, and closed-set PTv3-20.}
\label{tab:app_vlm_full}
\begin{center}
\scriptsize
\setlength{\tabcolsep}{2.6pt}
\resizebox{\textwidth}{!}{%
\begin{tabular}{@{}llcccccccc@{}}
\toprule
Frozen VLM / Inventory & Pure RGB & Text-Box~\cite{kocour2026structured} & Auto +OBB & SOR+Q-OBB & \textbf{Vernier3D} & $\Delta$ vs.\ Pure [95\% CI] & Calls & Per-Task (Sz / Abs / Rel / Rm) \\
\midrule
DeepSeek-Flash (Ctrl 2\%)$^\dagger$ & 43.00 & 32.20 & 37.10 & 86.60 & \textbf{88.20} {\tiny[83.4, 92.5]} & \textcolor{vgreen}{\textbf{+45.20}} {\tiny[+37.8, +52.9]} & 1.83 & 89.2 / 90.4 / 92.0 / 81.2 \\
Qwen3-VL-8B (Ctrl 2\%)$^\dagger$ & 37.40 & 34.70 & 37.40 & 85.60 & \textbf{83.30} {\tiny[76.6, 89.3]} & \textcolor{vgreen}{\textbf{+45.90}} {\tiny[+38.2, +53.4]} & 2.02 & 89.6 / 90.4 / 72.0 / 81.2 \\
Llama-4-Maverick (Ctrl 2\%)$^\dagger$ & 40.00 & 21.60 & 35.30 & 85.80 & \textbf{90.10} {\tiny[85.9, 93.6]} & \textcolor{vgreen}{\textbf{+50.10}} {\tiny[+43.4, +57.1]} & 1.55 & 89.6 / 93.6 / 96.0 / 81.2 \\
\midrule
Zero-GT PTv3-20 (3-VLM Mean) & 40.13 & -- & 40.40 & -- & 43.60 {\tiny(43.3/46.8/40.7)} & +3.47 {\tiny(Table~\ref{tab:supp_ptv3})} & 1.76 & 53.3 / 24.1 / 29.3 / 67.6 \\
Llama-4-Maverick (Zero-GT OF3D+S200)$^\dagger$ & 40.00 & -- & -- & 72.80 & \textbf{75.50} {\tiny[68.4, 82.3]} & \textcolor{vgreen}{\textbf{+35.50}} {\tiny[+26.4, +45.1]} & 1.53 & 68.0 / 68.8 / 84.0 / 81.2 \\
DeepSeek-Flash (Zero-GT OF3D+S200)$^\dagger$ & 43.00 & 54.90 & 65.80 & 73.50 & \textbf{72.60} {\tiny[65.3, 79.5]} & \textcolor{vgreen}{\textbf{+29.60}} {\tiny[+20.2, +39.2]} & 1.66 & 70.0 / 67.2 / 72.0 / 81.2 \\
Qwen3-VL-8B (Zero-GT OF3D+S200)$^\dagger$ & 37.40 & -- & -- & 67.60 & \textbf{66.30} {\tiny[57.6, 75.0]} & \textcolor{vgreen}{\textbf{+28.90}} {\tiny[+19.3, +38.3]} & 1.75 & 61.6 / 58.4 / 64.0 / 81.2 \\
Qwen2.5-VL-7B (Local Zero-GT OF3D+S200)$^\dagger$ & 20.10 & 25.50 & 50.40 & 64.50 & \textbf{61.80} {\tiny[54.4, 69.3]} & \textcolor{vgreen}{\textbf{+41.70}} {\tiny[+30.9, +53.4]} & 1.76 & 66.8 / 47.2 / 52.0 / 81.2 \\
\bottomrule
\end{tabular}%
}
\end{center}
{\scriptsize $^\dagger$Tail-adaptive ASDD + full-room occupancy. API/exec failures scored 0.0 (Qwen3-8B had 2/1 rate-limit 429s).}
\end{table}

\begin{table}[ht]
\caption{Full per-VLM closed-set Zero-GT PTv3-20 breakdown ($n=100$). Closed-set 20-class PTv3 misses long-tail labels (\texttt{tv}, \texttt{backpack}, \texttt{trash bin}), causing all three VLMs to stall near Pure RGB before upgrading to \texttt{OneFormer3D+PTv3-ScanNet200}.}
\label{tab:supp_ptv3}
\begin{center}
\begin{small}
\begin{tabular}{@{}lcccccc@{}}
\toprule
VLM (Zero-GT PTv3-20) & Pure & OBB & \textbf{Vernier3D} & $\Delta$ vs.\ Pure & Calls & Sz / Abs / Rel / Rm \\
\midrule
DeepSeek-Flash & 43.00 & 38.40 & 43.30 {\scriptsize[34.6, 52.5]} & +0.30 {\scriptsize[-9.4, +10.4]} & 1.57 & 60.0 / 21.6 / 24.0 / 67.6 \\
Qwen3-VL-8B & 37.40 & 44.20 & 46.80 {\scriptsize[38.4, 55.5]} & +9.40 {\scriptsize[-0.7, +19.6]} & 2.23 & 50.4 / 25.2 / 44.0 / 67.6 \\
Llama-4-Maverick$^*$ & 40.00 & 38.60 & 40.70 {\scriptsize[32.9, 48.9]} & +0.70 {\scriptsize[-9.1, +11.1]} & 1.49 & 49.6 / 25.6 / 20.0 / 67.6 \\
\bottomrule
\end{tabular}
\end{small}
\end{center}
{\scriptsize $^*$Llama-4-Maverick PTv3-20 had 8--10 OpenRouter timeouts strictly scored 0.0.}
\end{table}

\section{Complete Extended Quantitative Tables and Ablations}
\label{app:extended_tables}
This section provides the complete, unabridged quantitative tables summarized in Section~\ref{sec:experiments}: Table~\ref{tab:app_vsi_full} reports all 23 rows of the VSI-Bench ScanNet benchmark (including all four RGB-video VLM references, clustered outlier clumps, and 0\%/5\% floater comparisons against classical \texttt{SOR+Q-OBB} and \texttt{ROR+LCC}); Table~\ref{tab:app_audit_full} provides the complete four-VLM DesktopObjects360 real-photograph audit (including F1\%, Llama-4-Maverick, and compact Qwen3-VL-8B) alongside the 20-room ScanNet viewpoint selection ablation; and Table~\ref{tab:app_kitti_abl} details the full unmodified-GT KITTI-360 LiDAR noise sweep (0\%--5\% multipath outliers), held-out scene-split conformal calibration, and cross-representation component ablations across ScanNet, five real 3DGS segmentors on SplatSeg-360, and KITTI-360.

\begin{table}[ht]
\caption{Complete 23-row quantitative comparison on official VSI-Bench metric tasks (88/88 ScanNet rooms, 1,047/1,051 Qs; extending Table~\ref{tab:vsi_scannet}). Equal-RoomFP rows share the identical floor-only 2D occupancy room footprint (64.89\% \texttt{RoomSz}) to strictly isolate object geometry (\textbf{Obj3}).}
\label{tab:app_vsi_full}
\begin{center}
\scriptsize
\setlength{\tabcolsep}{3.0pt}
\resizebox{\textwidth}{!}{%
\begin{tabular}{@{}llccccccccc@{}}
\toprule
Group / Regime & Method & Mask / mIoU & \textbf{Obj3 (\%)} & \textbf{Avg4 (\%)} & ObjSize & AbsDist & RelDist & RoomSz & AbsMAE (cm) & SzMAE (cm) \\
\midrule
\multirow{4}{*}{\emph{Ref.\ RGB-Video VLMs}$^\dagger$}
 & GPT-4o~\cite{vsibench} & RGB Video & -- & 34.00$^*$ & 43.80 & 5.30 & -- & 38.20 & -- & -- \\
 & Spatial-MLLM-4B~\cite{wu2025spatialmllm} & RGB Video & 46.40 & 46.08 & 63.10 & 34.80 & 41.30 & 45.10 & -- & -- \\
 & VG-LLM-8B~\cite{zheng2025vgllm} & RGB Video & 47.63 & 51.23 & 58.60 & 37.70 & 46.60 & 62.00 & -- & -- \\
 & VLM-3R-7B~\cite{fan2025vlm3r} & RGB Video & 61.33 & 62.78 & 69.20 & 49.40 & 65.40 & 67.10 & -- & -- \\
\midrule
\multirow{3}{*}{\emph{Real Neural PC}$^\ddagger$}
 & Point Transformer V3~\cite{ptv3} {\tiny(OBB$\to$\textbf{+V3D})} & 76.6\% & 38.0$\to$\textbf{39.3} & 41.69$\to$\textbf{46.97} & 55.9$\to$55.7 & 21.5$\to$\textbf{26.9} & 36.7$\to$35.3 & 52.6$\to$\textbf{70.0} & 150.1$\to$140.4 & 39.2$\to$39.7 \\
 & Sonata~\cite{wu2025sonata} {\tiny(OBB$\to$\textbf{+V3D})} & 72.3\% & 33.1$\to$\textbf{36.0} & 37.76$\to$\textbf{44.08} & 51.5$\to$\textbf{51.7} & 14.1$\to$\textbf{21.2} & 33.8$\to$\textbf{35.0} & 51.7$\to$\textbf{68.4} & 169.3$\to$159.3 & 38.7$\to$39.4 \\
 & Utonia~\cite{zhang2026utonia} {\tiny(OBB$\to$\textbf{+V3D})} & \textbf{77.5\%} & 34.3$\to$\textbf{35.5} & 38.85$\to$\textbf{43.87} & 50.3$\to$50.3 & 17.7$\to$\textbf{24.0} & 35.1$\to$32.2 & 52.4$\to$\textbf{69.0} & 164.5$\to$153.7 & 40.4$\to$40.4 \\
\midrule
\multirow{5}{*}{\shortstack[l]{\emph{Equal-RoomFP}\\\emph{Boundary Bleed}\\{\tiny(80.5\% mIoU)}}}
 & OBB-Box (+Same RoomFP) & 80.5\% & 43.19 & 48.61 & 23.37 & 24.41 & 81.78 & 64.89 & 82.4 & 61.8 \\
 & Raw-Mask (+Same RoomFP) & 80.5\% & 49.84 & 53.60 & 23.37 & 35.07 & 91.09 & 64.89 & 66.8 & 61.8 \\
 & ROR+LCC (+Same RoomFP, 11.1\,ms) & 80.5\% & 70.69 & 69.24 & 62.75 & 62.12 & 87.21 & 64.89 & 34.9 & 21.8 \\
 & SOR+Q-OBB (+Same RoomFP, 49.2\,ms) & 80.5\% & 77.35 & 74.23 & \textbf{68.62} & 69.62 & \textbf{93.80} & 64.89 & 27.6 & \textbf{14.9} \\
 & \textbf{Vernier3D (Ours, 9.6\,ms, 5.1$\times$ faster)} & 80.5\% & \textbf{78.01} & \textbf{74.73} & 66.49 & \textbf{75.68} & 91.86 & 64.89 & \textbf{21.6} & 19.7 \\
\midrule
\multirow{3}{*}{\shortstack[l]{\emph{Equal-RoomFP}\\\emph{Clustered Clumps}}}
 & OBB-Box / Raw-Mask (+Same RoomFP) & -- & 62.42 / 71.46 & 63.03 / 69.82 & 52.16 & 51.36 / 76.17 & 83.72 / 86.05 & 64.89 & 49.0 / 24.1 & 28.6 \\
 & ROR+LCC / SOR+Q-OBB (+Same RoomFP) & -- & 89.63 / \textbf{90.85} & 83.44 / \textbf{84.36} & 86.85 / \textbf{90.20} & 87.07 / \textbf{87.39} & \textbf{94.96} & 64.89 & \textbf{12.9} / \textbf{12.9} & 10.0 / 8.1 \\
 & \textbf{Vernier3D (Ours, +Same RoomFP)} & -- & 90.15 & 83.83 & 88.88 & 86.61 & \textbf{94.96} & 64.89 & 13.7 & \textbf{8.0} \\
\midrule
\multirow{4}{*}{\shortstack[l]{\emph{Clean (0\% fl.)}\\\emph{\& 5\% Floaters}\\{\tiny(Equal RoomFP)}}}
 & OBB-Box / Raw-Mask (0\% fl., Same RmFP) & GT (Oracle) & 91.22 / \textbf{92.65} & 84.64 / \textbf{85.71} & \textbf{95.84} & 85.57 / \textbf{87.91} & 92.25 / 94.19 & 64.89 & 16.2 / \textbf{12.6} & \textbf{4.0} \\
 & \textbf{Vernier3D / SOR+Q-OBB (0\% fl., Same RmFP)} & GT (Oracle) & \textbf{91.32} / 91.22 & \textbf{84.71} / 84.64 & \textbf{92.08} / 91.15 & 86.52 / \textbf{87.16} & \textbf{95.35} & 64.89 & 14.1 / \textbf{13.3} & \textbf{6.9} / 8.1 \\
 & OBB-Box / Raw-Mask (5\% fl., Same RmFP) & -- & 41.07 / 56.00 & 47.02 / 58.22 & 21.54 & 22.20 / 57.30 & 79.46 / 89.15 & 64.89 & 89.5 / 41.3 & 60.3 \\
 & \textbf{Vernier3D / SOR+Q-OBB (5\% fl., Same RmFP)} & -- & 91.59 / \textbf{92.20} & 84.91 / \textbf{85.37} & 92.25 / \textbf{92.53} & 87.16 / \textbf{90.26} & \textbf{95.35} / 93.80 & 64.89 & 13.4 / \textbf{10.9} & \textbf{6.9} / 7.0 \\
\bottomrule
\end{tabular}%
}
\end{center}
{\scriptsize $^*$Full 8-task VSI-Bench overall average~\cite{vsibench}.}
\end{table}

\begin{table}[ht]
\caption{Complete four-VLM SplatSeg-360 DesktopObjects360 real-photo visual-witness audit ($n{=}60$; 30 aligned + 30 silent slips; raw error 33.80\%) and 20-room ScanNet viewpoint selection ablation (80 pairs), extending Table~\ref{tab:audit_compact}.}
\label{tab:app_audit_full}
\begin{center}
\begin{small}
\begin{tabular}{@{}lccccc@{}}
\toprule
\multicolumn{6}{@{}l}{\emph{(a) Complete DesktopObjects360 Real-Photo Audit \& Zero-GT Turn-2 Repair ($n{=}60$)}} \\
VLM / Condition & Catch\% & FalseRej\% & \textbf{BalAcc\%} & F1\% & RelErr\%$\downarrow$ \\
\midrule
Always-Reject Baseline (50/50) & 100.0 & 100.0 & 50.0 & 66.7 & -- \\
\midrule
\emph{Qwen3-VL-235B (Open MoE):} & & & & & \\
\quad Blind-JSON / Text-Label-Only & 83.3 / 10.0 & 90.0 / 20.0 & 46.7 / 45.0 & 61.0 / 15.4 & 33.8 / 33.8 \\
\quad Random / Vis-Only ($\gamma{=}0$) Photo & 73.3 / 70.0 & 46.7 / 16.7 & 63.3 / 76.7 & 66.7 / 75.0 & 7.55 / 11.7 \\
\quad \textbf{Parallax Dual Photo [$v_1^*,v_2^*$]} & 83.3 & \textbf{10.0} & \textbf{86.7} & \textbf{86.2} & \textbf{5.28} \\
\midrule
\emph{DeepSeek-Flash (Closed):} & & & & & \\
\quad Blind-JSON / Text-Label-Only & 100 / 40.0 & 100 / 33.3 & 50.0 / 53.3 & 66.7 / 46.2 & 33.8 / 33.8 \\
\quad Random / Vis-Only ($\gamma{=}0$) Photo & 90.0 / 93.3 & 70.0 / 40.0 & 60.0 / 76.7 & 69.2 / 80.0 & 3.02 / 1.39 \\
\quad \textbf{Parallax Dual Photo [$v_1^*,v_2^*$]}$^\ddagger$ & \textbf{96.7} & \textbf{26.7} & \textbf{85.0} & \textbf{86.6} & \textbf{0.88} \\
\midrule
Llama-4-Maverick (Blind / Text / \textbf{Dual}) & 100 / 20 / \textbf{100} & 100 / 10 / 80 & 50 / 55 / \textbf{60.0} & 67 / 31 / \textbf{71.4} & 33.8 / 33.8 / \textbf{1.88} \\
Qwen3-VL-8B (Blind / \textbf{Vis} / Dual) & 27 / 33 / 10 & 43 / \textbf{17} / 6.7 & 42 / \textbf{58.3} / 52 & 31 / \textbf{44.4} / 17 & 33.8 / \textbf{22.8} / 31.1 \\
\midrule
\multicolumn{6}{@{}l}{\emph{(b) Viewpoint Selection Ablation (20 ScanNet Rooms, 80 Pairs)}} \\
View Policy & \multicolumn{2}{c}{Joint Visibility $\uparrow$} & \multicolumn{2}{c}{Foreshortening $|\cos|$ $\downarrow$} & Time (ms) \\
\midrule
Nearest / Random Camera & \multicolumn{2}{c}{10.0\% / 36.2\%} & \multicolumn{2}{c}{0.480 / 0.548} & 0.1 \\
Visibility-Only ($\gamma{=}0$) & \multicolumn{2}{c}{\textbf{88.8\%}} & \multicolumn{2}{c}{0.457} & 5.91 \\
\textbf{Parallax-Optimal $\Phi(v)$} & \multicolumn{2}{c}{85.0\%} & \multicolumn{2}{c}{\textbf{0.369}} & 6.33 \\
\bottomrule
\end{tabular}
\end{small}
\end{center}
{\scriptsize $^\ddagger$Stitched dual banner on DeepSeek-Flash reaches 86.7\% BalAcc, 87.9\% F1, 0.83\% RelErr; native 2-image lifts Qwen3-235B $+18.4$\,pp (68.3\%$\to$86.7\%).}
\end{table}

\begin{table}[ht]
\caption{Complete unmodified-GT KITTI-360 LiDAR car-gap MAE (0\%--5\% multipath outliers, 58 pairs, zero GT trimming), held-out scene-split conformal calibration (95\% nominal), and cross-representation component ablations across ScanNet (88 rooms, 2\% fl.), 5 real 3DGS segmentors on SplatSeg-360 (11 scenes, Table~\ref{tab:real_3dgs_seg}), and KITTI-360 (6 blocks, 2\% out.).}
\label{tab:app_kitti_abl}
\begin{center}
\begin{small}
\begin{tabular}{@{}lcccccc@{}}
\toprule
\multicolumn{7}{@{}l}{\emph{(a) Unmodified-GT KITTI-360 Car Gap MAE (cm $\downarrow$, 58 Pairs)}} \\
Noise Rate & OBB & Raw & SOR & ROR+LCC & \textbf{Vernier3D} & Gain vs.\ OBB \\
\midrule
0\% (Raw LiDAR) & 99.74 & \textbf{0.00} & 16.71 & 16.94 & \textbf{14.20} & $7.0\times$ \\
1\% Outliers & 113.28 & 15.41 & 15.17 & 17.06 & \textbf{14.98} & $7.6\times$ \\
2\% Outliers & 118.47 & 24.48 & \textbf{13.06} & 17.52 & 14.16 & $8.4\times$ \\
5\% Outliers & 150.73 & 51.50 & \textbf{13.58} & 19.41 & 17.27 & $8.7\times$ \\
\midrule
\multicolumn{7}{@{}l}{\emph{(b) Held-Out Scene-Split Conformal Calibration (2\% Outliers, 95\% Nominal)}} \\
Dataset (Eval Pairs) & \multicolumn{2}{c}{Raw $1.96\delta_\ell$ (Cov / Width)} & $q_{95}$ & \multicolumn{3}{c}{\textbf{Calibrated} (Cov / Width)} \\
\midrule
ScanNet-2\% (159, 50/50 split) & \multicolumn{2}{c}{55.3\% / 24.8\,cm} & 6.75 & \multicolumn{3}{c}{\textbf{94.3\%} / 85.6\,cm} \\
KITTI-2\% (135, 6-fold CV) & \multicolumn{2}{c}{82.2\% / 41.1\,cm} & 6.46 & \multicolumn{3}{c}{\textbf{94.1\%} / 138.9\,cm} \\
\midrule
\multicolumn{7}{@{}l}{\emph{(c) Cross-Representation Component Ablations}} \\
& \multicolumn{2}{c}{ScanNet (88, 2\% fl.)} & \multicolumn{2}{c}{Real 3DGS (5 models)} & \multicolumn{2}{c}{KITTI-360 (2\% out.)} \\
\cmidrule(lr){2-3}\cmidrule(lr){4-5}\cmidrule(lr){6-7}
Variant & Avg\%$\uparrow$ & RmSz$\uparrow$ & Avg\%$\uparrow$ & ClickG$\uparrow$ & Gap (cm)$\downarrow$ & Len (cm)$\downarrow$ \\
\midrule
\textbf{Vernier3D (Default)} & 87.72 & 77.84 & \textbf{68.76} & 76.98 & \textbf{3.71}$^\dagger$ & \textbf{6.47}$^\dagger$ \\
\quad w/o Coherence Gate & 82.90 & 62.05 & 68.69 & 76.99 & 28.25 & 20.36 \\
\quad w/o 26-Conn.\ Guard & -- & -- & 68.16 & \textbf{77.69} & -- & -- \\
\quad w/o Tail-Adapt.\ Trim & \textbf{88.77} & 77.50 & 58.13 & 66.86 & 26.39 & 53.50 \\
\quad w/o $k$-Median ($k{=}1$) & 87.81 & 77.84 & 68.47 & 76.63 & 5.70 & 6.47 \\
\quad w/o Quantile Extent & 87.93 & 77.84 & 61.36 & 66.86 & 3.71 & 10.98 \\
\quad w/o Occupancy Room & 72.55 & 17.16 & -- & -- & -- & -- \\
\bottomrule
\end{tabular}
\end{small}
\end{center}
{\scriptsize $^\dagger$Internal relative sensitivity vs.\ clean core; unmodified 0\%-noise LiDAR GT shown in panel (a).}
\end{table}

\end{document}